\documentclass{article}
\usepackage{iclr2027_conference,times}
\usepackage[T1]{fontenc}
\usepackage[utf8]{inputenc}
\usepackage{amsmath,amssymb}
\usepackage{graphicx}
\usepackage{xcolor}
\usepackage{colortbl}
\usepackage{tikz}
\usepackage{fontawesome5}
\usepackage{overpic}
\usepackage{booktabs}
\usepackage{multirow}
\usepackage{siunitx}
\usepackage{placeins}
\usepackage{wrapfig}
\usepackage{tabularx}
\usepackage{titletoc}

\usepackage{hyperref}
\usepackage{url}

\usepackage{cleveref}

\crefname{figure}{Fig.}{Figs.}
\Crefname{figure}{Fig.}{Figs.}
\crefname{appendixfigure}{\textbf{Appendix} Fig.}{\textbf{Appendix} Figs.}
\Crefname{appendixfigure}{\textbf{Appendix} Fig.}{\textbf{Appendix} Figs.}

\crefname{table}{Tab.}{Tables}
\Crefname{table}{Tab.}{Tables}
\crefname{appendixtable}{\textbf{Appendix} Tab.}{\textbf{Appendix} Tabs.}
\Crefname{appendixtable}{\textbf{Appendix} Tab.}{\textbf{Appendix} Tabs.}

\crefname{section}{Sec.}{Secs.}
\Crefname{section}{Sec.}{Secs.}

\crefname{subsection}{Sec.}{Secs.}
\Crefname{subsection}{Sec.}{Secs.}

\crefname{equation}{Eq.}{Eqs.}
\Crefname{equation}{Eq.}{Eqs.}

\crefname{appendix}{\textbf{Appendix}}{\textbf{Appendices}}
\Crefname{appendix}{\textbf{Appendix}}{\textbf{Appendices}}

\usepackage{subcaption}

\newcommand{\dlt}[1]{\makebox[2.3em][l]{\textsuperscript{#1}}}

\newcounter{runinpara}
\newcommand{\myPara}[1]{%
    \par\noindent
    \refstepcounter{runinpara}%
    \textbf{#1.}\enspace\ignorespaces
}

\title{Whose Motion Is It? Learning Motion-Source Attribution in Vision-Language Models}
\author{Yao Fu\textsuperscript{1}, Kanglei Zhou\textsuperscript{1,*}, Ziyi Chang\textsuperscript{2}, Liyuan Wang\textsuperscript{1}\\
\textsuperscript{1}Department of Psychological and Cognitive Sciences, Tsinghua University \quad \textsuperscript{2}Inria Rennes\\
\textsuperscript{*}Corresponding author: \texttt{zhoukanglei@tsinghua.edu.cn}}
\iclrfinalcopy

\begin{document}
\maketitle

\begin{abstract}
    Video-language reasoning requires understanding how visual content evolves over time.
    Yet such changes may arise from camera motion, target-object dynamics, or both, making their physical source ambiguous.
    We identify a recurring failure mode in current video-language models (VLMs), termed \textbf{motion-source misattribution}, where observed changes are attributed to the wrong physical source.
    Our empirical analysis shows that motion judgments are not reliably bound to the queried target, source information is recoverable but not reliably source-selective, and camera and object evidence interact non-additively when both motions co-occur.
    These findings reveal a clear gap, as encoding motion cues does not guarantee organizing them by physical source.
    To address this gap, we propose \textbf{MoSDeR} (\textbf{Mo}tion-\textbf{S}ource \textbf{De}composition and \textbf{R}easoning), which structures temporal evidence into query-conditioned camera and object factors.
    MoSDeR first binds motion evidence to the queried entity, then routes the two factors into the native reasoning pathway, and finally composes them non-exclusively under concurrent motion.
    To evaluate motion-source attribution across diverse conditions, we curate a unified target-level benchmark spanning egocentric and allocentric settings, indoor interactions, autonomous-driving scenes, and diverse camera--object motion configurations.
    Across three VLMs, MoSDeR exceeds the runner-up in Overall accuracy by 3.64\% on our benchmark and 6.75\% on OmniVCHall on average, indicating consistent attribution gains and broader downstream benefits.\footnote{Code is available at \url{https://github.com/5vb76/MoSDeR}.}
\end{abstract}

\section{Introduction}
\label{sec:introduction}

\begin{figure}[tbp]
    \centering
    \begin{overpic}[width=\linewidth]{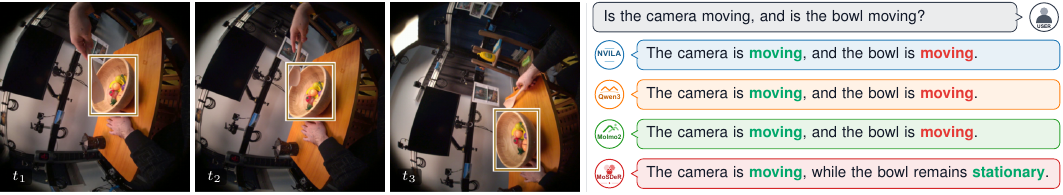}
        \put(0,16.2){\tikz\node[fill=white,fill opacity=0.8,text opacity=1,inner sep=1pt]{\tiny\sf\textbf{(a)}};}
    \end{overpic}
    \begin{overpic}[width=\linewidth]{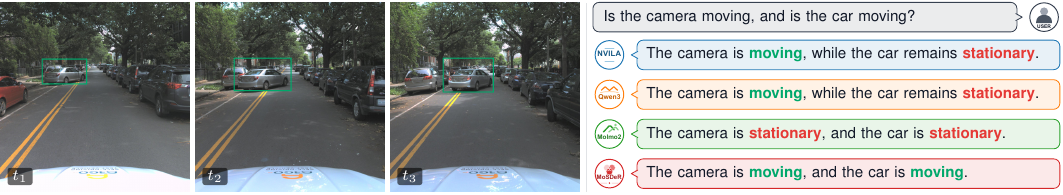}
        \put(0,16.2){\tikz\node[fill=white,fill opacity=0.8,text opacity=1,inner sep=1pt]{\tiny\sf\textbf{(b)}};}
    \end{overpic}
    \begin{overpic}[width=\linewidth]{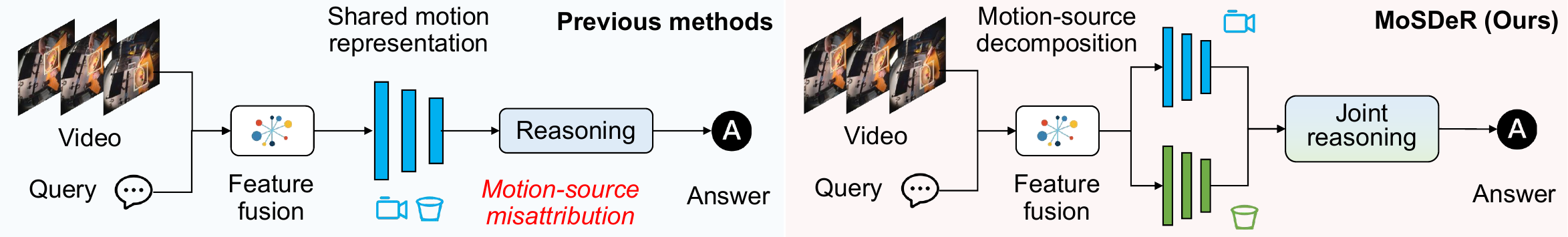}
        \put(0,13.5){\tikz\node[fill=white,fill opacity=0.8,text opacity=1,inner sep=1pt]{\tiny\sf\textbf{(c)}};}
        \put(50,13.5){\tikz\node[fill=white,fill opacity=0.8,text opacity=1,inner sep=1pt]{\tiny\sf\textbf{(d)}};}
    \end{overpic}
    \caption{\textbf{Motion-source misattribution.}
        (a)--(b) Existing VLMs can recognize visual motion but misattribute its physical source, confusing camera motion with target-object motion.
        (c) Prior methods typically reason from shared motion representations in which camera and object cues are not explicitly organized by source.
        (d) MoSDeR instead decomposes query-conditioned motion evidence into camera and object factors and jointly composes them for reasoning.}
    \label{fig:teaser}
    \setcounter{subfigure}{0}
    \refstepcounter{subfigure}\label{fig:teaser-a}
    \refstepcounter{subfigure}\label{fig:teaser-b}
    \refstepcounter{subfigure}\label{fig:teaser-c}
    \refstepcounter{subfigure}\label{fig:teaser-d}
\end{figure}

Video-language reasoning requires understanding not only what appears in a video, but also how objects, actions, and spatial relations evolve over time.
Such temporal reasoning is central to egocentric understanding~\citep{li2026egocentric,lin2022egovlp}, autonomous driving~\citep{wilson2021argoverse2}, and video question answering~\citep{patraucean2023perception,li2024mvbench,fu2025videomme}.
However, visual changes across frames can arise from both scene dynamics and changes in viewpoint, making image-space motion inherently ambiguous.
A stationary object may appear to move as the camera moves (see \cref{fig:teaser-a}), while a moving object can remain nearly fixed when tracked by the camera (see \cref{fig:teaser-b}).
Reliable video-language reasoning therefore requires distinguishing viewpoint-induced changes from the physical dynamics of the queried object~\citep{xue2026pixels}.

Despite recent progress in temporal reasoning, separating the physical sources of motion remains challenging.
Video architectures strengthen cross-frame modeling to capture evolving appearance and motion patterns~\citep{wang2024internvideo2,zeng2025timesuite}, while trajectory-based representations provide persistent object-centric cues across time~\citep{zheng2025trajectory,zheng2026trajtok}.
Recent methods incorporate camera dynamics~\citep{lin2025camerabench}, geometric structure~\citep{zhou2026dsr}, and region-level or 4D motion cues~\citep{yang2026rgpt,cho2026fourdpqa} to support more physically grounded video understanding.
As summarized conceptually in \cref{fig:teaser-c}, these advances improve temporal representation and reasoning, but typically do not explicitly organize motion evidence according to whether it originates from the camera or the queried object.
As a result, viewpoint-induced changes and target-object dynamics can still be conflated during reasoning, particularly when both occur simultaneously.
This failure is illustrated in \cref{fig:teaser-a,fig:teaser-b}: strong VLMs can detect temporal changes yet incorrectly attribute them to camera or target-object motion.

We refer to this failure as \textbf{motion-source misattribution}, where a model observes temporal changes but attributes them to the wrong physical source.
To understand why this occurs, we systematically diagnose motion-source reasoning across multiple VLM families and uncover three findings.
First, models exhibit unreliable \emph{target-conditioned attribution}, indicating that motion evidence is not consistently bound to the queried object (see \cref{fig:source-diagnostics-a,fig:source-diagnostics-b}).
Second, source-related information is partially recoverable from intermediate representations, yet it does not reliably exert \emph{source-selective influence} on final decisions (see \cref{fig:source-diagnostics-c}).
Third, camera and object evidence interacts non-additively when both motions co-occur (see \cref{fig:source-diagnostics-d}).
Together, these findings reveal a clear gap. \textbf{Encoding motion cues does not guarantee organizing them by physical source}.

Motivated by these findings, we propose \textbf{MoSDeR} (\textbf{Mo}tion-\textbf{S}ource \textbf{De}composition and \textbf{R}easoning), which explicitly organizes temporal evidence by physical source, as illustrated in \cref{fig:teaser-d}.
To address unreliable target-conditioned attribution, MoSDeR first binds motion evidence to the queried entity and derives query-conditioned camera and object factors.
To bridge the gap between recoverable source information and final decisions, source-selective adaptation routes the two factors into the native visual and language reasoning pathways.
To handle concurrent motion, the factors remain non-exclusive and are jointly composed by the decoder, allowing camera and object dynamics to contribute simultaneously.
Together, these designs transform native temporal features into query-aware, source-selective, and composable representations for video-language reasoning.

To evaluate motion-source attribution, we curate a unified target-level benchmark spanning egocentric and allocentric settings, indoor interactions, autonomous-driving scenes, and diverse camera--object motion configurations from four public video datasets, namely ADT-LiteOffice~\citep{pan2023aria}, HOT3D~\citep{banerjee2025hot3d}, TACO-V1-allocentric~\citep{liu2024taco}, and AV2~\citep{wilson2021argoverse2}.
Across NVILA, Qwen3, and Molmo2~\citep{liu2025nvila,bai2025qwen3vl,clark2026molmo2}, MoSDeR exceeds the runner-up in Overall accuracy by 3.64\% on average.
On OmniVCHall~\citep{xing2026omnivchall}, it exceeds the runner-up by 6.75\%, confirming downstream transfer.

Our contributions are threefold.
(1) We identify and diagnose \textbf{motion-source misattribution} in VLMs.
(2) We propose \textbf{MoSDeR}, which binds motion evidence to the queried target, routes camera and object factors into reasoning, and composes them non-exclusively under concurrent motion.
(3) We curate a target-level benchmark and demonstrate that source-aware motion decomposition improves both source attribution and downstream video-language reasoning.\footnote{Related work is discussed in \cref{sec:related-work}.}

\section{Empirical Analysis}
\label{sec:empirical-analysis}

\myPara{Motion-Source Reasoning Formulation}\label{subsec:3-1}%
Given a video $V$ and a query $q$ about a target entity, a VLM predicts $\hat{a}=f(V,q)$ from the observed temporal visual evidence.
We characterize the physical source of this evidence using two non-exclusive binary variables, $y_c\in\{0,1\}$ for camera motion and $y_o(q)\in\{0,1\}$ for motion of the queried target relative to the scene.
Their combination $s(V,q)=(y_c,y_o(q))$ defines four states, namely neither, camera-only, object-only, and concurrent motion.
Motion-source attribution requires camera evidence to remain invariant across target queries in the same video, while object evidence should follow the corresponding queried entity.

\myPara{Diagnostic Setup}\label{subsec:3-2}%
We study NVILA-Lite-8B (\textbf{NVILA})~\citep{liu2025nvila}, Qwen3-VL-8B-Instruct (\textbf{Qwen3})~\citep{bai2025qwen3vl}, and Molmo2-O-7B (\textbf{Molmo2})~\citep{clark2026molmo2}, representing efficient video processing, general multimodal instruction, and open video understanding with grounding, respectively.
AV2 provides state-balanced natural coverage of all four camera--target motion configurations, while same-video HOT3D target pairs isolate whether motion judgments follow the queried entity~\citep{wilson2021argoverse2,banerjee2025hot3d}.
Matched controlled variants isolate camera and target contributions under fixed scene content.
Details are provided in \cref{subsec:implementation-backbones,subsec:additional-diagnostic-protocol}.

\begin{figure}[t]
    \centering
    \includegraphics[width=\linewidth]{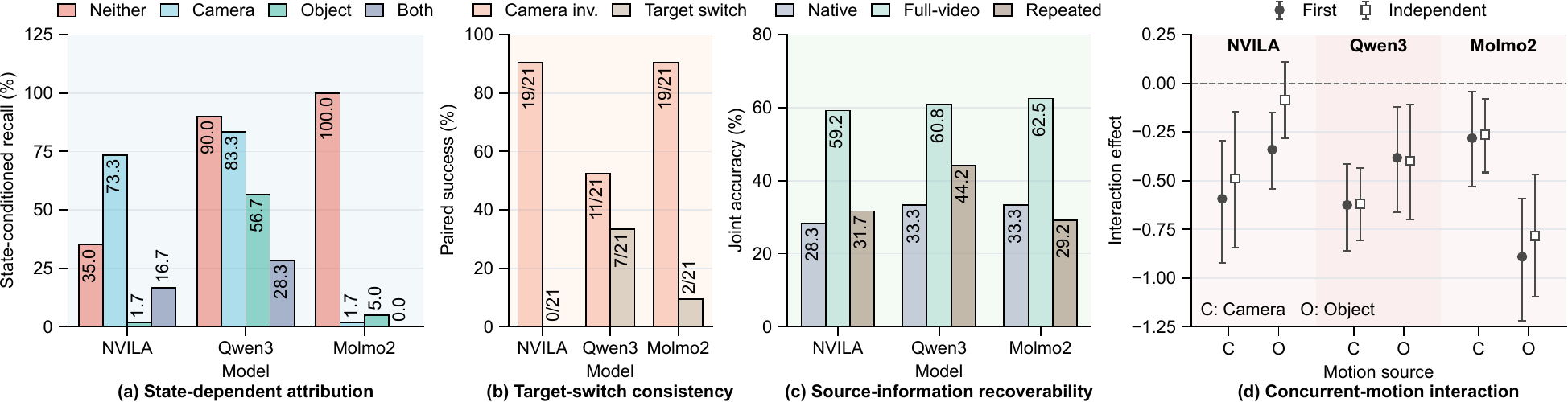}
    \caption{\textbf{Diagnosing motion-source misattribution in existing VLMs.}
        (a) Models exhibit strong state-dependent attribution biases across the four camera--object motion states.
        (b) Target switching within the same video reveals unreliable target-conditioned attribution, with at most 7/21 pairs answered fully correctly.
        (c) Source information is partially recoverable from intermediate representations, since full-video probes substantially outperform native predictions, whereas repeated-frame inputs reduce recoverability.
        (d) Camera and object evidence interacts non-additively under concurrent motion, with the pattern largely reproduced by an independent construction.}
    \label{fig:source-diagnostics}
    \setcounter{subfigure}{0}
    \refstepcounter{subfigure}\label{fig:source-diagnostics-a}
    \refstepcounter{subfigure}\label{fig:source-diagnostics-b}
    \refstepcounter{subfigure}\label{fig:source-diagnostics-c}
    \refstepcounter{subfigure}\label{fig:source-diagnostics-d}
\end{figure}

\myPara{Finding 1: Motion Judgments Are Not Reliably Bound to the Queried Target}\label{subsec:3-3}%
We first examine whether motion judgments follow the queried entity.
As shown in \cref{fig:source-diagnostics-a}, all three models exhibit clear state-dependent biases. NVILA achieves 73.3\% recall on camera-only cases but only 1.7\% on object-only cases, while Molmo2 reaches 100.0\% on neither-moving cases but performs poorly once motion is present. Qwen3 is more balanced, yet its recall drops to 28.3\% under concurrent motion.
We then fix the video and switch the queried target.
As shown in \cref{fig:source-diagnostics-b}, the camera judgment should remain unchanged while the object judgment should follow the selected target, yet across 21 target pairs, the best model answers both queries fully correctly in only 7/21 cases.
\cref{fig:additional-target-switch} provides a complementary AV2 example of this target-dependent attribution failure.
These results indicate that recognizing motion does not ensure reliable target-conditioned attribution.

\myPara{Finding 2: Source Information Is Partially Recoverable but Not Reliably Used Selectively}\label{subsec:3-4}%
We test whether intermediate representations contain source information that the native model does not use selectively.
As shown in \cref{fig:source-diagnostics-c}, full-video linear probes raise four-state accuracy from 28.3\% to 59.2\% for NVILA, 33.3\% to 60.8\% for Qwen3, and 33.3\% to 62.5\% for Molmo2.
Probe accuracy estimates linearly available source information rather than a competing predictor, and our conclusion rests on contrasts with repeated-frame and permutation controls.
Repeating one frame reduces probe accuracy to 31.7\%, 44.2\%, and 29.2\%, respectively, showing that temporal variation contributes to recoverability.
Yet recoverability does not imply selective decoder use~\citep{hewitt2019probes,elazar2021amnesic}. Under stricter content isolation it varies across model families, while source-direction interventions yield no reliable object-selective effects across families.
Further results in \cref{subsec:additional-recoverability,subsec:additional-source-interventions} expose a gap between recoverable source information and evidence that reliably guides the native model's motion-source decision under these controls.

\myPara{Finding 3: Concurrent Motion Produces Non-Additive Source Evidence}\label{subsec:3-5}%
Finally, we examine how camera and object evidence interacts under concurrent motion.
Using matched constructions covering neither, camera-only, object-only, and both-motion states, we measure whether the incremental evidence contributed by one source changes when the other is present.
As shown in \cref{fig:source-diagnostics-d}, all six model--source interactions are negative in the first construction, with confidence intervals entirely below zero.
An independent construction reproduces five of the six effects, with only the NVILA object interval crossing zero.
Further matched-interaction analyses and competence checks appear in \cref{subsec:additional-motion-interactions}.
These results establish non-additive source evidence under concurrent motion without isolating a failure to compose otherwise mastered single-source judgments.

\myPara{Implications}\label{subsec:3-6}%
The three findings expose a failure in motion-source reasoning.
Motion evidence is not always bound to the queried entity, recoverable source information does not reliably influence decisions, and source-specific evidence becomes non-additive under concurrent motion.
The two larger models we tested also show this failure, as without MoSA training Qwen3.5-27B reaches only 34.33\% on camera-only motion and GPT-6.1 Sol only 53.33\% when neither source moves (see \cref{tab:mosa-main-results}).
Improving motion-source reasoning therefore requires more than stronger temporal features. Motion evidence must be bound to the query, used selectively by source, and remain composable under concurrent motion.
These insights motivate the source-aware design introduced next.

\section{Motion-Source Decomposition and Reasoning (\textbf{MoSDeR})}
\label{sec:mosder}

\subsection{Framework Overview}
\label{subsec:framework-overview}

\begin{figure}[t]
    \centering
    \includegraphics[width=\linewidth]{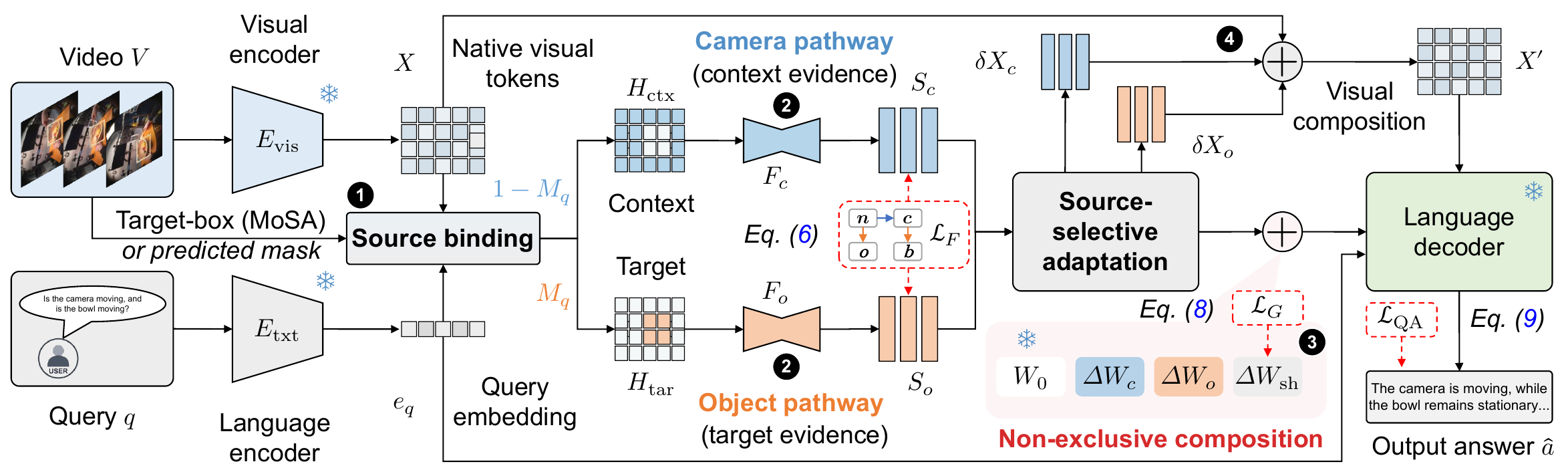}
    \caption{\textbf{Overview of MoSDeR.}
        Source binding splits visual evidence into target and context with the mask $M_q$, taken from the target box $B$ on MoSA and predicted otherwise.
        Each factor drives its own visual residual and decoder branch, and both stay active in the decoder.
        Numbers mark the binding step and the three training stages, dashed boxes give losses, and {\faSnowflake[regular]} marks frozen modules.}
    \label{fig:framework}
\end{figure}

As illustrated in \cref{fig:framework}, MoSDeR augments a pretrained VLM with a structured pipeline for source binding, selective routing, and joint composition.
Given a video $V$ and a language query $q$, the visual encoder produces tokens $X=E_{\mathrm{vis}}(V)$, which the language decoder consumes to generate an answer $\hat{a}$.
MoSDeR preserves this native multimodal interface while introducing two query-conditioned factors that organize temporal evidence according to its physical source.

The framework contains three coupled components.
First, \emph{query-conditioned source binding} associates visual evidence with the queried entity and derives object and camera factors $S_o$ and $S_c$ from target-related and contextual dynamics.
Second, \emph{source-selective adaptation} connects each factor to both visual tokens and a dedicated decoder branch, allowing structured source evidence to influence language decisions directly.
Third, \emph{non-exclusive source composition} retains both pathways as distinct but jointly available inputs to the decoder when camera and object motion coexist.
\cref{fig:framework} marks the training stages. Stage~2 grounds each pathway only with its own source label through $\mathcal{L}_F$ (see \cref{eq:factor-loss}), stage~3 trains the shared branch with $\mathcal{L}_G$ (see \cref{eq:generation-loss}), and stage~4 refines the bounded visual residual (see \cref{eq:bounded-refinement}).
The following subsections describe each component together with the supervision used to establish its intended behavior during training and inference in a unified model.

\subsection{Query-Conditioned Source Binding}
\label{subsec:source-binding}

\myPara{Design Rationale}
Finding~\hyperref[subsec:3-3]{1} shows that motion recognition alone does not ensure that the resulting judgment follows the entity specified by the query.
A scene-level temporal representation is therefore insufficient when the same video can support different object-motion judgments under different target queries.
MoSDeR first binds visual evidence to the queried entity and then factorizes target-related and contextual dynamics into object- and camera-oriented temporal representations.

\myPara{Query-Conditioned Evidence Allocation}
Let $X\in\mathbb{R}^{T\times N\times D}$ denote the native visual tokens and $M_q\in[0,1]^{T\times N}$ their soft assignment to the query target.
The resulting query-conditioned pooling operation produces temporally indexed target and context features $H_{\mathrm{tar}}=\operatorname{Pool}(X,M_q)$ and $H_{\mathrm{ctx}}=\operatorname{Pool}(X,1-M_q)$.
This partition allocates evidence without assigning its source, because target regions may contain viewpoint changes, while context need not remain static.

On MoSA, the queried target is specified by its box, so $M_q$ is derived from the box and the task is target-specified attribution, $P(y_c,y_o\mid V,q,B)$. The box identifies the target only and carries no motion or answer information. For general video questions without boxes, $M_q$ is predicted from the visual tokens and question stem, which corresponds to $P(y_c,y_o\mid V,q)$. The predicted mask peaks inside the target box in 60.37\% of MoSA test frames, against 35.42\% for the frame center and 8.35\% for a random point (see \cref{subsec:review-mask}).
From the frozen question embedding $e_q$, we form $k_q=W_q\operatorname{LN}(e_q)$ and $k_{tij}=W_v\operatorname{LN}(X_{tij})$.
Their scaled dot product, together with a tokenwise bias, determines each query-conditioned target-membership score as follows:
\begin{equation}
    M_{q,tij}
    =
    \sigma\!\left(
    \frac{k_{tij}^{\mathsf T}k_q}{\sqrt{d_k}}
    +w_b^{\mathsf T}k_{tij}+b
    \right).
    \label{eq:target-router}
\end{equation}
The allocator is trained with balanced binary cross-entropy on sparse target-box occupancy annotations, never on motion labels or answers, and is then frozen in all later training stages.

\myPara{Source-Specific Temporal Factorization}
The allocated streams serve as inputs to object-oriented and camera-oriented temporal adapters rather than constituting source assignments by themselves.
Given $H=\{H_t\}_{t=1}^{T}$, adapter $s\in\{o,c\}$ first computes $U_{s,t}=\operatorname{LN}_{s,\mathrm{in}}(H_t)$ and the temporal difference $d_{s,t}=U_{s,t}-U_{s,t-1}$, with $d_{s,1}=0$.
The implemented two-layer GELU bottleneck defines the source-specific projection as
\begin{equation}
    P_s(x)
    =
    W_s^{\mathrm{up}}
    \operatorname{GELU}
    \!\left(
    W_s^{\mathrm{down}}x+b_s^{\mathrm{down}}
    \right)
    +b_s^{\mathrm{up}}.
    \label{eq:source-bottleneck}
\end{equation}
The adapter then mixes the projected features across the temporal dimension:
\begin{equation}
    Z_s=P_s([U_s;d_s])+E_s,
    \qquad
    F_s(H)=
    \operatorname{LN}_{s,\mathrm{out}}
    \!\left(
    Z_s+\operatorname{GELU}(T_s(Z_s))
    \right),
    \label{eq:source-factor}
\end{equation}
where $E_s$ is a temporal embedding and $T_s$ mixes information across time.
Factors $S_o=F_o(H_{\mathrm{tar}})$ and $S_c=F_c(H_{\mathrm{ctx}})$ share temporal indexing but use distinct transformations.

\subsection{Source-Selective Adaptation}
\label{subsec:source-adaptation}

\myPara{Design Rationale}
Finding~\hyperref[subsec:3-4]{2} reveals that source information can be recoverable from intermediate representations without reliably influencing the corresponding answer.
Explicit factors $S_o$ and $S_c$ are therefore useful only if they are connected to the native decision pathway.
MoSDeR routes each factor into both the visual representation and source-specific decoder adaptation.

\myPara{Source-Conditioned Visual and Decoder Updates}
Let $M_o=M_q$, $M_c=1-M_q$, and let $\mathcal{E}(\cdot)$ align a source sequence with the native visual time axis and broadcast it spatially.
Before residual refinement, source $s$ produces the spatially allocated residual update $\delta X_s^{(0)}=M_s\odot\mathcal{E}(\eta S_s)$, where $\eta$ injects source-structured temporal evidence without composing the two routes.

Inside selected decoder projections, each source factor modulates a dedicated low-rank branch~\citep{hu2022lora}.
The corresponding gate and source-conditioned low-rank update are defined as
\begin{equation}
    g_s=
    \tanh\!\left(
    G_s\operatorname{mean}_{t}S_s
    \right),
    \qquad
    \delta_s(h;S_s)
    =
    \alpha B_s\!\left[(A_sh)\odot g_s\right].
    \label{eq:source-decoder-route}
\end{equation}
Here, $A_s$ and $B_s$ are source-specific low-rank factors and $\alpha$ is their scaling coefficient. Together, the visual and decoder interfaces let each factor affect generation through complementary routes.

\myPara{Source-Factor Grounding}
We ground the two pathways using trajectory-derived binary source labels $y_c$ and $y_o$, but apply supervision through the native decoder rather than an auxiliary classifier.
Let $n$, $c$, $o$, and $b$ denote the four canonical answers, and let $\ell_s(k)$ be the mean answer-token log probability of candidate $k$ under source route $s$.
The grounding margins are
\begin{equation}
    m_c=\ell_c(c)-\ell_c(n),
    \qquad
    m_o=
    \frac{1}{2}
    \left[
        \ell_o(o)-\ell_o(n)
        +\ell_o(b)-\ell_o(c)
        \right].
    \label{eq:source-margins}
\end{equation}
This asymmetry reflects the implemented supervision sets. Camera grounding uses direct camera-only versus neither pairs, whereas object grounding preserves object contrast across both camera states by averaging the two available toggles.
We retain these implemented contrasts rather than introducing an untested symmetric objective and optimize the factorization loss
\begin{equation}
    \mathcal{L}_{F}
    =
    \sum_{s\in\{c,o\}}
    \operatorname{softplus}
    \!\left(
    -(2y_s-1)(m_s+b_s)
    \right),
    \label{eq:factor-loss}
\end{equation}
where $b_s$ is a learned intercept.
Only the supervised source pathway is active at this stage, grounding its temporal adapter, decoder branch, and visual injection.
Since $m_c$ compares answers that differ only in camera state and each term of $m_o$ compares answers that differ only in object state, camera motion alone cannot raise the object margin. Source separation thus comes from this supervision and the separate parameters, not from the mask, and we refer to $S_c$ and $S_o$ as source-supervised factors rather than a guaranteed physical disentanglement of camera and object motion.

\subsection{Non-Exclusive Source Composition}
\label{subsec:source-composition}

\myPara{Design Rationale}
Finding~\hyperref[subsec:3-5]{3} shows that source-specific evidence becomes less effective when camera and object motion co-occur.
This motivates preserving the identity of both sources while allowing their contributions to coexist during generation.
MoSDeR retains camera and object motion as two non-exclusive factors rather than using a single categorical source label.

\myPara{Joint Source Composition}
To preserve the native visual stream without suppressing either route, we combine the two source-conditioned visual updates as $X^{(0)}=X+\delta X_o^{(0)}+\delta X_c^{(0)}$.
At each selected decoder projection, the shared and source-specific routes compose as
\begin{equation}
    h'
    =
    W_0h
    +\delta_o(h;S_o)
    +\delta_c(h;S_c)
    +\delta_{\mathrm{sh}}(h),
    \label{eq:decoder-composition}
\end{equation}
where $W_0$ is frozen and $\delta_{\mathrm{sh}}$ is a shared language adaptation.
Because the camera and object routes are conditioned independently, activating one source does not suppress the other.
Their joint binary state yields four motion configurations, in which neither source moves, only the camera moves, only the object moves, or both sources move.
This avoids a separate four-way head while keeping both source routes active within a single decoder pass for concurrent-motion reasoning.

\myPara{Language Alignment and Refinement}
After source-factor grounding, we freeze the source components and train the shared language branch to produce complete answers.
With token sets $I_C$, $I_O$, $I_S$, and $I_D$ for the four output fields, we optimize the following field-balanced generation objective:
\begin{equation}
    \mathcal{L}_{G}
    =
    \frac{1}{4}
    \sum_{k\in\{C,O,S,D\}}
    \operatorname{NLL}_{I_k},
    \label{eq:generation-loss}
\end{equation}
The field-balanced loss prevents token-count dominance, and we refine the visual route as
\begin{equation}
    \Delta_s
    =
    \beta\,
    \sigma\!\left(\gamma_s(\bar S_s)\right)
    \odot
    \tanh\!\left(R_s(\bar S_s)\right),
    \qquad
    \bar S_s=
    \operatorname{LN}\!\left(
    \operatorname{stopgrad}(S_s)
    \right).
    \label{eq:bounded-refinement}
\end{equation}
The refined source updates enter the final visual route through the following additive composition:
\begin{equation}
    \delta X_s
    =
    M_s\odot
    \mathcal{E}\!\left(\eta S_s+\Delta_s\right),
    \qquad
    X'=X+\delta X_o+\delta X_c.
    \label{eq:refined-visual-composition}
\end{equation}
At this refinement stage, all preceding parameters remain fixed, and only the residual functions $\gamma_s$ and $R_s$ are optimized.
Zero initialization of the residual output preserves the preceding solution at the start of refinement, while $\beta$ bounds each correction throughout optimization.

\subsection{Training and Inference}
\label{subsec:training-inference}

\myPara{Downstream Adaptation}
During downstream adaptation, the learned query-conditioned allocator replaces externally supplied target boxes.
The training objective jointly optimizes general video-language question answering and source-supervised rehearsal in a unified loss:
\begin{equation}
    \mathcal{L}_{\mathrm{QA}}
    =
    \mathbb{E}_{(V,q,a)\sim\mathcal{D}_{\mathrm{QA}}}
    \ell(a\mid V,q)
    +
    \mathbb{E}_{(V,B,q_{\mathrm{src}},a)\sim\mathcal{D}_{\mathrm{src}}}
    \ell(a\mid V,B,q_{\mathrm{src}}),
    \label{eq:qa-loss}
\end{equation}
where $\ell$ is the mean answer-token negative log-likelihood.
Under this objective, the temporal source modules, source-conditioned decoder factors and gates, shared language branch, and explicit residual modules are jointly updated.
The base VLM, query-conditioned allocator, and factor intercepts remain frozen.
The rehearsal term preserves the learned camera and object source structure while the model adapts to broader video-language tasks under the unified training objective.

\myPara{Inference}
For general video-language reasoning, MoSDeR receives only the video $V$ and language query $q$.
The query-conditioned allocator produces $M_q$, the temporal pathways derive $S_o$ and $S_c$, and their source-conditioned contributions are composed directly by the native decoder.
No trajectories, source labels, or intermediate motion states are required.
For controlled MoSA evaluation, target boxes instantiate $M_q$ to separate attribution from localization. The boxes identify the queried target without supplying trajectories, motion-source labels, or answers to the model.

\section{Experiments}

\subsection{Experimental Setting}

\myPara{Datasets}%
To evaluate motion-source attribution, we curate \textbf{MoSA} (see \cref{fig:mosa-overview}), a target-level benchmark spanning egocentric, allocentric, indoor-interaction, and autonomous-driving settings. The details are provided in \cref{sec:bench}.
We also evaluate on OmniVCHall~\citep{xing2026omnivchall}, an independent video-hallucination benchmark with 9,027 VQA samples from 823 videos.
It covers eight hallucination types, including object, action, relation, temporal, and camera-related reasoning, and evaluates isolated and compositional hallucinations.
We use it to assess whether MoSDeR generalizes beyond motion-source attribution to broader video-language reasoning.

\myPara{Metrics}%
For MoSA, we report accuracy for four motion states (Neither, Camera, Object, and Both), followed by source-dataset, macro-averaged, and pooled results.
For OmniVCHall~\citep{xing2026omnivchall}, we follow the official protocol and report Isolated, Compositional, and Overall accuracy.

\myPara{Implementation Details}
Fine-tuning uses backbone-specific LoRA~\citep{hu2022lora} (rank 32, $\alpha={}$32) on the attention projections of four late decoder layers, with the vision encoder, projector, and language model frozen, and the same data and prompts as MoSDeR (see \cref{subsec:implementation-configuration}), whereas MoSDeR retains native visual tokenization and decoding.
Each source pathway uses a two-layer GELU bottleneck, 10-to-10 temporal mixer, low-rank decoder branch, and zero-initialized bounded residual.
Following prior work~\citep{yang2026rgpt,cho2026fourdpqa}, all backbones sample 20 frames at native resolutions. We use bottleneck width 32, decoder rank 8, effective batch size 8, and 625 updates per stage.
AdamW learning rates are 10\textsuperscript{$-$4}/2\,$\times$\,10\textsuperscript{$-$4}/10\textsuperscript{$-$2} for temporal adapters/decoder branches/decision biases during source factorization, 10\textsuperscript{$-$4} for shared adaptation, and 5\,$\times$\,10\textsuperscript{$-$4} for residual refinement.
After occupancy supervision, we freeze the allocator, and refinement updates only $\gamma_s$ and $R_s$.
Downstream adaptation jointly updates the temporal, decoder, shared-language, and residual modules with source-supervised rehearsal.
For fair comparison, trained methods use the same raw backbone and ordered MoSA split. Complete details appear in \cref{sec:implementation-details}.

\subsection{Results and Analysis}

\begin{wrapfigure}[10]{r}{0.48\textwidth}
    \centering
    \includegraphics[width=\linewidth]{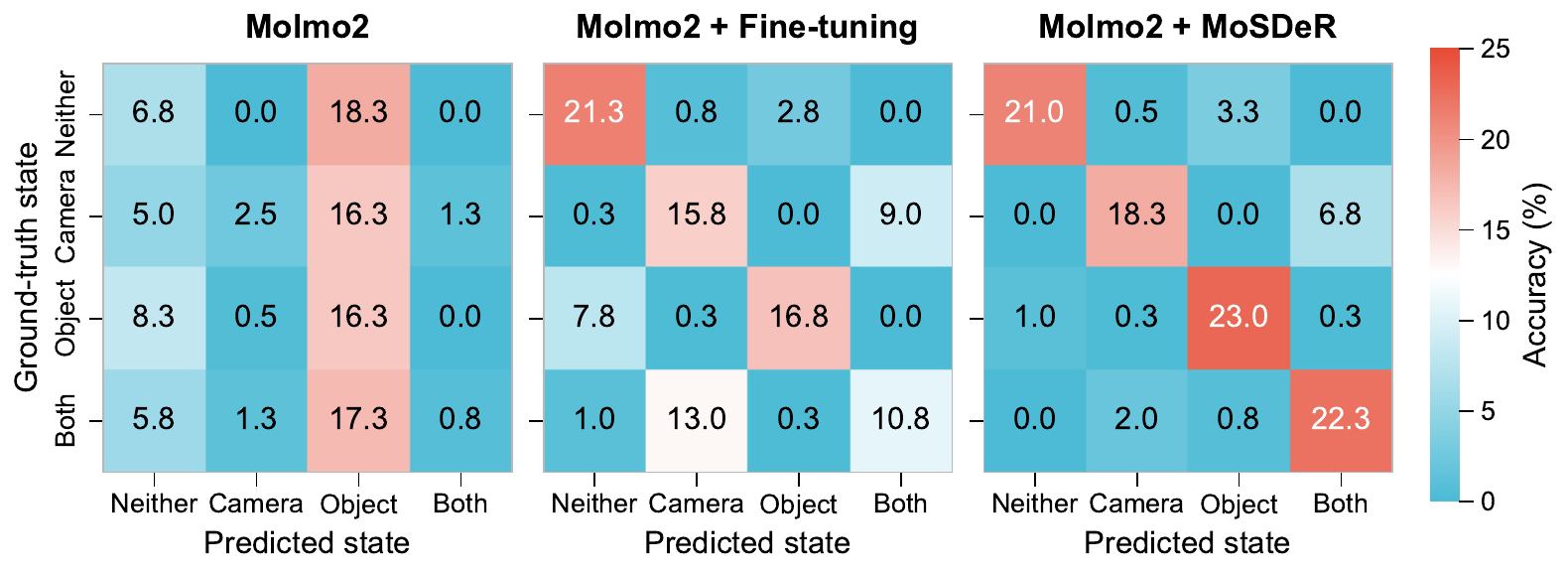}
    \caption{\textbf{Four-state confusion matrices.}}
    \label{fig:detailed-motion-source-confusion}
\end{wrapfigure}

\textbf{Motion-Source Attribution on MoSA.}\enspace
MoSA tests whether VLMs attribute motion to its physical source. On the test set in \cref{tab:mosa-main-results}, MoSDeR improves Overall over budget-matched fine-tuning by 11.08\%, 11.75\%, and 16.25\% on NVILA, Qwen3, and Molmo2, respectively, and group-bootstrap 95\% intervals of these gaps exclude zero (see \cref{subsec:review-ci}). Gains are largest on Both (48.00\%, 26.00\%, and 36.67\%), supporting simultaneous preservation of camera and object evidence, and Object also improves by 13.67--18.67\%. Consistently, the fixed 400-case validation audit in \cref{fig:detailed-motion-source-confusion} is more diagonal after MoSDeR and shows fewer cross-state confusions than raw and fine-tuned models, indicating improved source separation rather than a dominant-state bias. TACO saturates in 11 of 12 trained configurations, so we emphasize the three non-saturated sources. MoSDeR consistently outperforms budget-matched fine-tuning on ADT and AV2 across all three backbones. Within the AV2 subset, where all four states co-occur in one source, MoSDeR also attains the highest pooled and Both accuracy (see \cref{tab:av2-state-wise}), indicating that the gains are not solely attributable to cross-dataset source identity.
The reference models without MoSA training still fail on one state each, and fine-tuning with MoSA training still fails on Both (36.33\% to 58.33\%), whereas MoSDeR keeps every state at 72.00\% or higher (see \cref{tab:mosa-main-results}).
MoSDeR also keeps its lead on longer AV2 clips and remains accurate with masks predicted without boxes (see \cref{subsec:review-long,subsec:review-mask}).

\begin{table}[t]
    \centering
    \caption{\textbf{Motion-source attribution on MoSA.}
        Aggregate attribution reports mixed-QA accuracy per ground-truth motion state. Avg. macro-averages source datasets, and Overall pools all samples. Best Overall is bolded. The first two rows are larger reference models without MoSA training.}
    \label{tab:mosa-main-results}
    \begingroup
    \scriptsize
    \setlength{\tabcolsep}{5pt}
    \renewcommand{\arraystretch}{1.1}
    \resizebox{\linewidth}{!}{%
        \begin{tabular}{@{}l*{10}{S[table-format=3.2,detect-weight=true,mode=text]}@{}}
            \toprule
            \multirow{2.5}{*}{\textbf{Model / Method}}
             & \multicolumn{4}{c}{\textbf{Aggregate attribution}}
             & \multicolumn{5}{c}{\textbf{Source dataset}}
             & {\multirow{2.5}{*}{\textbf{Overall}}}                                                                        \\
            \cmidrule(lr){2-5}\cmidrule(lr){6-10}
             & {Neither}                                          & {Camera} & {Object} & {Both}
             & {ADT}                                              & {HOT3D}  & {TACO}   & {AV2}  & {Avg.} &                 \\
            \midrule
            GPT-6.1 Sol
             & 53.33 & 90.67 & 77.33 & 92.00
             & 62.50 & 66.67 & 93.02 & 90.76 & 78.24 & 78.33 \\
            Qwen3.5-27B
             & 50.33 & 34.33 & 94.00 & 79.33
             & 50.21 & 50.00 & 97.70 & 68.75 & 66.67 & 64.50 \\
            \midrule
            NVILA (8B)
             & 1.67                                               & 32.67    & 63.67    & 85.33
             & 30.63                                              & 46.97    & 66.09    & 53.54  & 49.31  & 45.83           \\
            NVILA + Fine-tuning
             & 72.33                                              & 90.67    & 63.33    & 36.33
             & 58.75                                              & 69.70    & 100.00   & 59.58  & 72.01  & 65.67           \\
            NVILA + 4DP-QA \citep{cho2026fourdpqa}
             & 64.33                                              & 78.67    & 70.33    & 79.33
             & 72.50                                              & 74.24    & 80.46    & 71.04  & 74.56  & 73.17           \\
            NVILA + 4D-RGPT~\citep{yang2026rgpt}
             & 71.67                                              & 89.00    & 63.67    & 37.00
             & 59.17                                              & 69.70    & 100.00   & 58.33  & 71.80  & 65.33           \\
            NVILA + MoSDeR (Ours)
             & 73.67                                              & 72.00    & 77.00    & 84.33
             & 80.00                                              & 75.76    & 100.00   & 65.21  & 80.24  & \bfseries 76.75 \\
            \addlinespace[2pt]
            Qwen3 (8B)
             & 54.67                                              & 43.67    & 87.00    & 48.67
             & 48.96                                              & 42.42    & 90.23    & 58.75  & 60.09  & 58.50           \\
            Qwen3 + Fine-tuning
             & 85.00                                              & 73.67    & 75.33    & 58.33
             & 71.88                                              & 77.27    & 100.00   & 63.96  & 78.28  & 73.08           \\
            Qwen3 + 4DP-QA \citep{cho2026fourdpqa}
             & 95.00                                              & 68.33    & 93.33    & 70.33
             & 87.29                                              & 69.70    & 100.00   & 71.25  & 82.06  & 81.75           \\
            Qwen3 + 4D-RGPT~\citep{yang2026rgpt}
             & 84.00                                              & 71.67    & 75.33    & 60.00
             & 71.04                                              & 81.82    & 100.00   & 63.33  & 79.05  & 72.75           \\
            Qwen3 + MoSDeR (Ours)
             & 81.67                                              & 84.00    & 89.33    & 84.33
             & 91.46                                              & 75.76    & 100.00   & 73.96  & 85.29  & \bfseries 84.83 \\
            \addlinespace[2pt]
            Molmo2 (7B)
             & 58.67                                              & 37.67    & 62.00    & 30.00
             & 50.83                                              & 39.39    & 62.64    & 38.75  & 47.91  & 47.08           \\
            Molmo2 + Fine-tuning
             & 87.00                                              & 75.00    & 73.33    & 52.00
             & 71.04                                              & 74.24    & 100.00   & 62.08  & 76.84  & 71.83           \\
            Molmo2 + 4DP-QA \citep{cho2026fourdpqa}
             & 92.67
             & 65.00                                              & 99.00    & 78.67
             & 90.42
             & 71.21                                              & 100.00   & 73.13    & 83.69  & 83.83                    \\
            Molmo2 + 4D-RGPT~\citep{yang2026rgpt}
             & 86.00                                              & 76.00    & 73.33    & 50.67
             & 71.88                                              & 72.73    & 100.00   & 60.62  & 76.31  & 71.50           \\
            Molmo2 + MoSDeR (Ours)
             & 89.33                                              & 82.33    & 92.00    & 88.67
             & 95.83                                              & 80.30    & 100.00   & 77.08  & 88.30  & \bfseries 88.08 \\
            \bottomrule
        \end{tabular}%
    }
    \endgroup
\end{table}

\begin{table}[t]
    \centering
    \caption{\textbf{Downstream evaluation on OmniVCHall.}
        YNQA and MCQA denote yes/no and multiple-choice question answering,
        respectively. Each Overall pools its corresponding columns.}
    \label{tab:omnivchall-main-results}
    \begingroup
    \scriptsize
    \setlength{\tabcolsep}{7pt}
    \renewcommand{\arraystretch}{1.1}
    \resizebox{0.85\linewidth}{!}{%
        \begin{tabular}{@{}l*{7}{S[table-format=2.2,detect-weight=true,mode=text]}@{}}
            \toprule
            \multirow{2.5}{*}{\textbf{Model / Method}}
             & \multicolumn{3}{c}{\textbf{Isolated}}
             & \multicolumn{3}{c}{\textbf{Compositional}}
             & {\multirow{2.5}{*}{\textbf{Overall}}}                                                            \\
            \cmidrule(lr){2-4}\cmidrule(lr){5-7}
             & {YNQA}                                     & {MCQA}          & {Overall}
             & {YNQA}                                     & {MCQA}          & {Overall}       &                 \\
            \midrule
            NVILA (8B)
             & 60.60                                      & 51.50           & 56.90
             & 58.45                                      & 41.99           & 51.80           & 54.89           \\
            NVILA + Fine-tuning
             & 58.37                                      & 61.26           & 59.54
             & 68.72                                      & 67.48           & 68.22           & 62.97           \\
            NVILA + TriCD~\citep{xing2026omnivchall}
             & 68.84                                      & 61.73           & 65.95
             & 67.52                                      & 58.16           & 63.73           & 65.08           \\
            NVILA + MoSDeR (Ours)
             & \bfseries 69.15                            & \bfseries 70.90 & \bfseries 69.86
             & \bfseries 76.81                            & \bfseries 79.36 & \bfseries 77.84 & \bfseries 73.01 \\
            \addlinespace[2pt]
            Qwen3 (8B)
             & 73.89                                      & 60.28           & 68.36
             & 77.54                                      & 61.57           & 71.08           & 69.43           \\
            Qwen3 + Fine-tuning
             & \bfseries 79.43                            & 64.20           & \bfseries 73.24
             & 80.43                                      & 65.84           & 74.53           & 73.75           \\
            Qwen3 + TriCD~\citep{xing2026omnivchall}
             & 72.63                                      & 63.34           & 68.85
             & \bfseries 82.04                            & \bfseries 71.57 & \bfseries 77.81 & 72.39           \\
            Qwen3 + MoSDeR (Ours)
             & 78.01                                      & \bfseries 65.59 & 72.96
             & 79.71                                      & 68.68           & 75.25           & \bfseries 73.86 \\
            \addlinespace[2pt]
            Molmo2 (7B)
             & 62.03                                      & 50.12           & 57.18
             & 64.49                                      & 46.26           & 57.12           & 57.16           \\
            Molmo2 + Fine-tuning
             & 69.30                                      & 52.42           & 62.44
             & 72.22                                      & 51.96           & 64.03           & 63.07           \\
            Molmo2 + TriCD~\citep{xing2026omnivchall}
             & 65.07                                      & 55.12           & 61.02
             & 72.54                                      & 57.26           & 66.36           & 63.13           \\
            Molmo2 + MoSDeR (Ours)
             & \bfseries 74.53                            & \bfseries 74.83 & \bfseries 74.65
             & \bfseries 74.64                            & \bfseries 79.00 & \bfseries 76.40 & \bfseries 75.34 \\
            \bottomrule
        \end{tabular}%
    }
    \endgroup
\end{table}

\FloatBarrier

\myPara{Downstream Video-Language Reasoning}
We evaluate on OmniVCHall~\citep{xing2026omnivchall} to assess whether MoSDeR transfers beyond MoSA without target boxes at inference.
In \cref{tab:omnivchall-main-results}, MoSDeR achieves the best Overall accuracy for all three backbones, averaging 74.07\%, outperforming raw VLMs, budget-matched fine-tuning, and TriCD by 13.58\%, 7.47\%, and 7.20\%, respectively.
Compared with fine-tuning, Overall accuracy improves by 10.04\%, 0.11\%, and 12.27\% on NVILA, Qwen3, and Molmo2, while Compositional accuracy improves by 0.72--12.37\%.
Isolated accuracy also improves on NVILA and Molmo2 and dips slightly on Qwen3 ($-$0.28\%).
These results show that MoSDeR generalizes to broader video-language reasoning (see \cref{fig:qualitative-omni}).

\begin{figure}[!t]
    \centering
    \begingroup
    \phantomsubcaption\label{fig:unified-analysis-a}%
    \phantomsubcaption\label{fig:unified-analysis-b}%
    \phantomsubcaption\label{fig:unified-analysis-c}%
    \phantomsubcaption\label{fig:unified-analysis-d}%
    \phantomsubcaption\label{fig:unified-analysis-e}%
    \endgroup
    \includegraphics[width=\linewidth]{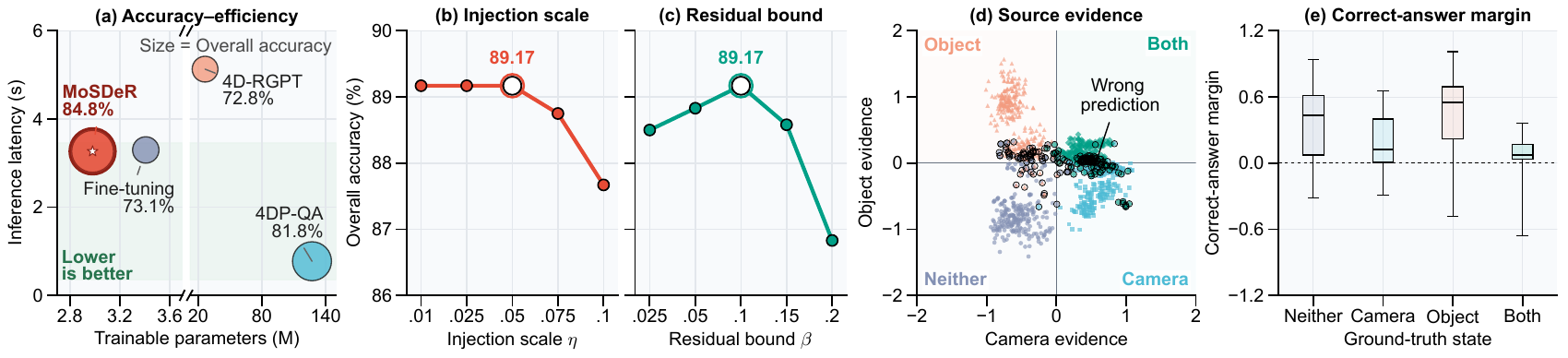}
    \caption{\textbf{Diagnostics.}
        (a) Accuracy--efficiency trade-off. (b)--(c) Molmo2 sensitivity to
        $\eta$ and $\beta$. (d)--(e) Source-score contrasts and
        correct-answer margins on 1,200 state-balanced samples.}
    \label{fig:unified-analysis}
\end{figure}

\myPara{Computational Efficiency}
\cref{fig:unified-analysis-a} illustrates the accuracy--efficiency trade-off on Qwen3, with full results for all backbones given in \cref{tab:computational-efficiency}. MoSDeR attains the best Overall accuracy (84.8\%) using only 2.982M trainable parameters and 3.267s inference latency, closely matching budget-matched fine-tuning (3.408M and 3.298s). Although 4DP-QA is faster, it requires 42.6$\times$ more trainable parameters, and 4D-RGPT uses 8.9$\times$ more parameters and is also slower.

\myPara{Hyperparameter Sensitivity}
\cref{fig:unified-analysis-b,fig:unified-analysis-c} demonstrate broad robustness. Overall remains 89.17\% for $\eta\in{}$[0.01, 0.05] and within 0.67\% of the selected result for $\beta\in{}$[0.025, 0.15]. White-centered markers denote the selected settings, with complete sweeps in \cref{tab:hyperparameter-sweep-index}.

\begin{wraptable}[13]{r}{0.56\textwidth}
    \centering
    \caption{\textbf{Ablation on MoSA validation set.}}
    \label{tab:ablation}
    \begingroup
    \scriptsize
    \setlength{\tabcolsep}{2pt}
    \renewcommand{\arraystretch}{1.05}
    \resizebox{\linewidth}{!}{%
    \begin{tabular}{@{}lrrrrr@{}}
        \toprule
        \textbf{Method}
        & \textbf{Neither}
        & \textbf{Camera}
        & \textbf{Object}
        & \textbf{Both}
        & \textbf{Overall} \\
        \midrule
        Fine-tuning
        & 85.00 & 77.67 & 78.33 & 59.33 & 75.08 \\

        Source-supervised Fine-tuning
        & 97.00 & 82.00 & 76.00 & 56.33 & 77.83 \\

        \midrule
        Global Binding
        & 97.67 & 94.67 & 36.67 & 37.00 & 66.50 \\

        Shared Factorization
        & 73.67 & 87.33 & 95.00 & 80.67 & 84.17 \\

        w/o Visual Injection
        & 83.67 & 84.67 & 95.67 & 85.00 & 87.25 \\

        w/o Decoder Routing
        & 75.33 & 25.33 & 57.33 & 13.00 & 42.75 \\

        Exclusive Composition
        & 93.33 & 96.67 & 38.67 & 40.33 & 67.25 \\

        \midrule
        \textbf{MoSDeR}
        & 87.00 & 83.67 & 96.00 & 90.00
        & \textbf{89.17} \\
        \bottomrule
    \end{tabular}%
    }
    \endgroup
\end{wraptable}
\myPara{Ablation Study}
\cref{tab:ablation} evaluates simpler baselines and components on the MoSA validation set using Molmo2.
MoSDeR reaches 89.17\% Overall versus 75.08\% for fine-tuning.
Adding camera/object auxiliary supervision raises shared LoRA to 77.83\%, but Both remains 56.33\%, so supervision alone does not recover MoSDeR.
Global binding lowers Overall to 66.50\%, especially for Object and Both, underscoring query-target evidence binding.
Shared factorization keeps the same $M_q$ binding but uses a single shared factor, reaching 84.17\%. The 5.00-point gap (9.33 on Both) reflects distinct source pathways rather than binding alone.
Suppressing source-specific decoder adapters reduces Overall and Both accuracy to 42.75\% and 13.00\%, whereas removing visual injection retains 87.25\% Overall, indicating unequal contributions from the two pathways.
Exclusive composition reduces Overall accuracy to 67.25\%, with Object and Both falling to 38.67\% and 40.33\%, supporting the need to preserve camera and object evidence as non-exclusive factors.

\begin{figure}[!t]
    \centering
    \begingroup
    \phantomsubcaption\label{fig:qualitative-mosa-a}%
    \phantomsubcaption\label{fig:qualitative-mosa-b}%
    \phantomsubcaption\label{fig:qualitative-mosa-c}%
    \endgroup
    \includegraphics[width=\linewidth]{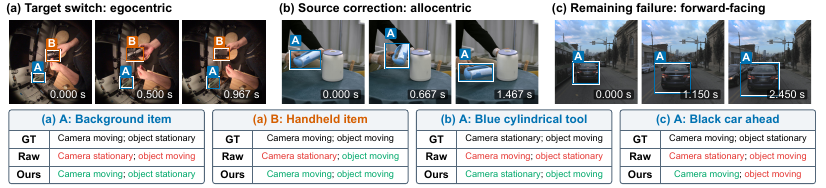}
    \caption{\textbf{Qualitative motion-source attribution on MoSA.}}
    \label{fig:qualitative-mosa}
\end{figure}

\begin{figure}[t]
    \centering
    \begingroup
    \phantomsubcaption\label{fig:review-controls-a}%
    \phantomsubcaption\label{fig:review-controls-b}%
    \phantomsubcaption\label{fig:review-controls-c}%
    \phantomsubcaption\label{fig:review-controls-d}%
    \endgroup
    \includegraphics[width=\linewidth]{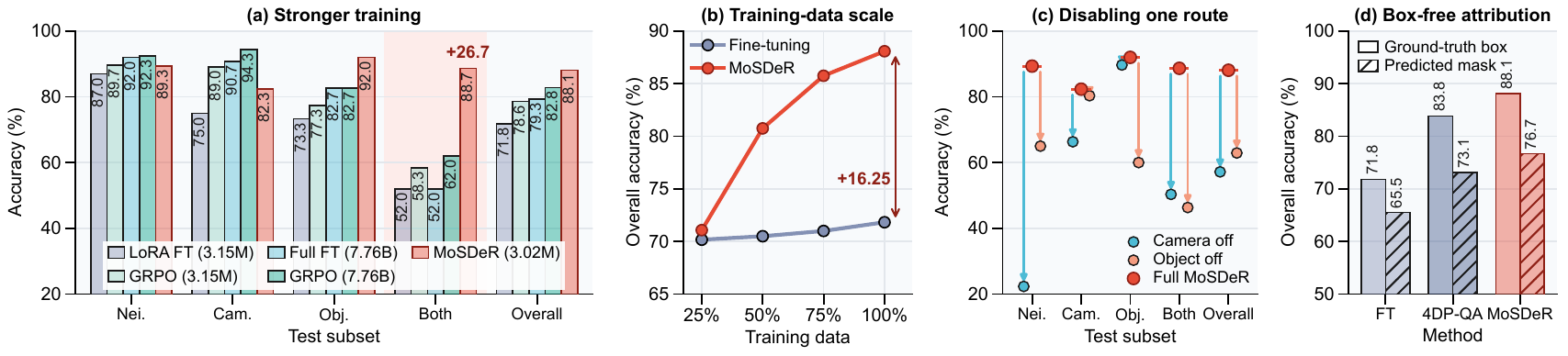}
    \caption{\textbf{Additional controls on the MoSA test set (Molmo2).} (a) Supervised fine-tuning (FT) and GRPO with the same data at 3.15M and 7.76B trainable parameters. (b) Training-data scale. (c) Route disabling at inference. (d) Ground-truth boxes or predicted masks. Nei., Cam., and Obj. denote neither, camera-only, and object-only motion. Exact values are in \cref{sec:review-results}.}
    \label{fig:review-controls}
\end{figure}

\myPara{Attribution Analysis}
Together, \cref{fig:unified-analysis-d,fig:unified-analysis-e,fig:qualitative-mosa}
connect score separation to observable source attribution. In
\cref{fig:unified-analysis-d}, the four states occupy their expected
camera--object regions, whereas errors cluster near zero-evidence boundaries,
localizing failures to weakly separated source contrasts. In
\cref{fig:unified-analysis-e}, 256 of 300 Both samples have positive
correct-answer margins, and camera-only is the strongest incorrect alternative for
233 of them, identifying concurrent motion as the closest remaining ambiguity.
\cref{fig:qualitative-mosa} grounds these patterns. Target switching preserves
camera attribution while changing object attribution, source routing corrects
an object-motion error under a fixed camera, and non-exclusive composition
recovers the missing camera cue when both sources move. A count-based audit across all four source states appears in
\cref{tab:qualitative-audit}.
\myPara{Stronger Training Controls}With the same training data on Molmo2, we combine supervised fine-tuning and RLVR~\citep{lambert2025tulu3} with GRPO~\citep{shao2024deepseekmath}, which optimizes the evaluation reward, at the budget of LoRA fine-tuning (3.15M) and of the full model (7.76B) (see \cref{fig:review-controls-a}). Full fine-tuning and GRPO raise Overall accuracy from 71.83\% to at most 82.83\%, mostly on the single-source states, but concurrent motion stays at 52.00\% to 62.00\% versus 88.67\% for MoSDeR. Almost all wrong answers on concurrent motion imply camera-only motion, so they attribute the whole motion to the camera instead of composing both sources, whereas MoSDeR, whose object route compares the target with its context, recovers 266 of these 300 cases. Within the MoSA training set, more data does not close the gap, as from 25\% to 100\% of it fine-tuning gains 1.67\% while MoSDeR gains 17.00\% and its lead grows from 0.92\% to 16.25\% (see \cref{fig:review-controls-b}).

\myPara{Route Disabling}Disabling one MoSDeR route on Molmo2 at inference without retraining tests whether each route carries its own source (see \cref{fig:review-controls-c}). Without the camera route, Camera drops by 16.00\% but Object by only 2.33\%, and without the object route, Object drops by 32.00\% but Camera by only 2.00\%. Neither and Both need both sources and drop under either removal, and the 67.00\% drop on Neither without the camera route shows that this route also detects a static camera.

\myPara{Box-Free Attribution}MoSA supplies the target box by design to separate attribution, $P(y_c,y_o\mid V,q,B)$, from localization errors. To measure $P(y_c,y_o\mid V,q)$, all methods replace the box by the same predicted mask $M_q$ (see \cref{fig:review-controls-d}). MoSDeR then reaches 76.67\% Overall, ahead of 4DP-QA (73.08\%) and fine-tuning (65.50\%), and 79.33\% on Both versus 60.33\% and 49.33\%. It even exceeds fine-tuning with ground-truth boxes, by 4.83\% in Overall accuracy. The loss falls mainly on object-only motion, which depends on the target region, while camera-only accuracy stays at 82.33\% because the camera route reads the context stream $1-M_q$, which still covers the scene.

\section{Conclusion and Discussion}

We identified \textbf{motion-source misattribution} as a recurring failure mode in video-language models, where temporal evidence may be present yet remain poorly bound to the queried target and physical source.
\textbf{MoSDeR} addresses this gap through query-conditioned binding, source-specific temporal factorization, source-selective adaptation, and non-exclusive composition.
Across three VLM families, it consistently improves motion-source attribution, especially under concurrent motion, and transfers to broader video-language reasoning on OmniVCHall.
On Molmo2, full fine-tuning and RLVR with the same data do not close these gains, and the two larger models we tested still fail on one motion state each.
Our study covers rigid targets in short clips, where trajectory labels define one motion state per window, and runs its training controls on one backbone. Extending it to non-rigid and articulated motion, long videos, and larger training sets is left for future work.

\newpage
\subsection*{Acknowledgments}
This work was supported in part by the National Natural Science Foundation of China under Grant T2622023, Grant 62406160, and Grant 62595773, in part by the Beijing Nova Program under Grant 202604841279, in part by the China Postdoctoral Science Foundation under Grant 2025M781489, and in part by its Postdoctoral Fellowship Program under Grant GZC20260911.

\subsection*{Reproducibility statement}
Dataset construction and splits are documented in \cref{sec:bench,tab:bench-splits}, evaluation controls in \cref{tab:bench-mixed-qa}, and model configurations in \cref{subsec:implementation-configuration,tab:backbone-instantiations}.

\subsection*{Ethics statement}
MoSA uses released public datasets under their terms and involves no new human-subject collection. Resources are for research, and deployment should consider privacy, surveillance, and domain bias.

\subsection*{AI Use Statement}
AI-assisted tools were used only for improving writing clarity, grammar checking, and minor editing during manuscript preparation.
The authors are solely responsible for the content, including the research methodology, all experimental results, and the conclusions drawn from them.

\bibliography{refs}
\bibliographystyle{iclr2027_conference}

\clearpage
\appendix
\renewcommand{\floatpagefraction}{0.8}
\renewcommand{\topfraction}{0.9}
\renewcommand{\bottomfraction}{0.8}
\renewcommand{\textfraction}{0.1}
\crefalias{figure}{appendixfigure}
\crefalias{table}{appendixtable}
\setcounter{figure}{0}
\setcounter{table}{0}
\setcounter{equation}{0}
\renewcommand{\thefigure}{A\arabic{figure}}
\renewcommand{\thetable}{A\arabic{table}}
\renewcommand{\theequation}{A\arabic{equation}}

\startcontents[appendices]
\section*{Appendix Contents}
\printcontents[appendices]{}{1}{\setcounter{tocdepth}{2}}

\section{Related Work}
\label{sec:related-work}

\myPara{Motion Representation and Viewpoint Dynamics}\label{subsec:2-1}%
Video understanding requires modeling temporal dynamics together with appearance.
Two-stream networks combine RGB appearance with optical flow, while video transformers and masked pretraining learn temporal representations directly from frame sequences~\citep{simonyan2014twostream,bertasius2021timesformer,tong2022videomae}.
Because image-space motion mixes scene dynamics and viewpoint changes, improved trajectories compensate for camera motion in action descriptors~\citep{wang2013trajectories}.
Recent work uses camera trajectories as semantic cues~\citep{xue2026pixels} and object trajectories as persistent representations~\citep{zheng2025trajectory,zheng2026trajtok}. Action quality assessment further evaluates fine-grained human motion in videos~\citep{zhou2024cofinal,zhou2026aqasurvey}, and probabilistic forecasting models future 3D human motion with calibrated uncertainty~\citep{ma2025uncertainty}.
For video generation, OrthoMotion disentangles camera and subject controls through orthogonal attention operators~\citep{meng2026orthomotion}.
We instead study how these physical sources are attributed and composed for VLM reasoning.

\begin{figure}[!h]
    \centering
    \includegraphics[width=0.8\linewidth]{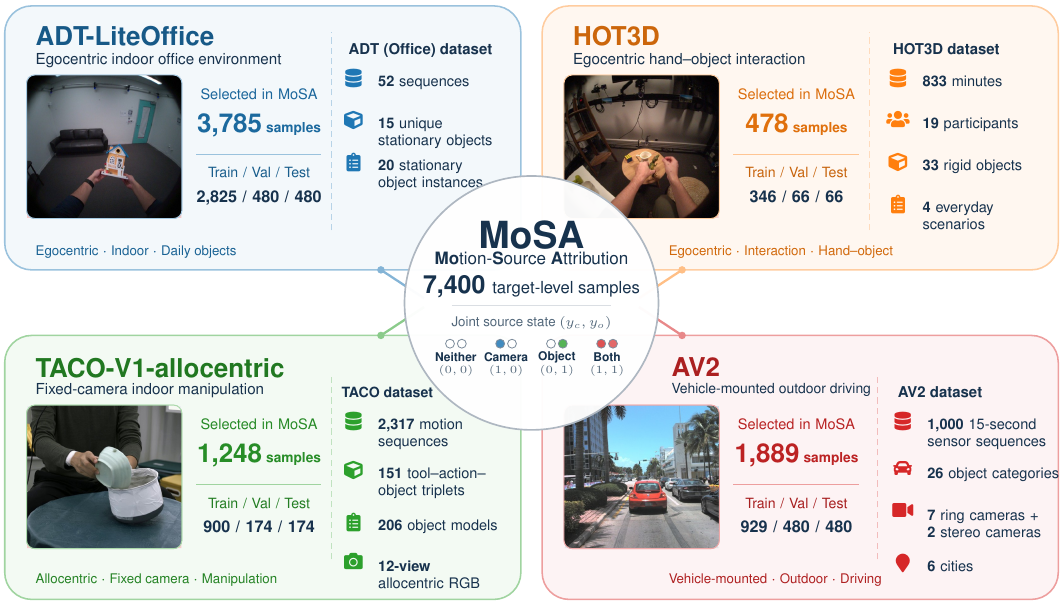}
    \caption{\textbf{Overview of the MoSA benchmark.}
        MoSA combines four complementary sources covering egocentric and allocentric views, indoor interaction and outdoor driving, and diverse camera and object motion configurations under a shared target-conditioned attribution protocol.}
    \label{fig:mosa-overview}
\end{figure}

\begin{table}[!htbp]
    \centering
    \caption{\textbf{Source datasets and selected recording subsets.}
        The table identifies the viewpoints and traceable physical annotations used to construct the MoSA benchmark.}
    \label{tab:bench-sources}
    \begingroup
    \small
    \setlength{\tabcolsep}{4pt}
    \renewcommand{\arraystretch}{1.15}
    \begin{tabularx}{\linewidth}{@{}l>{\raggedright\arraybackslash}m{0.255\linewidth}>{\raggedright\arraybackslash}m{0.18\linewidth}>{\raggedright\arraybackslash}X@{}}
        \toprule
        \textbf{Dataset} & \textbf{Selected subset}                                                 & \textbf{Viewpoint} & \textbf{Physical annotations} \\
        \midrule
        ADT
                         & Locally designated LiteOffice recognition sequences
                         & Egocentric, indoor
                         & Device trajectories, scene objects, instances, and boxes                                                                      \\
        \addlinespace[2pt]

        HOT3D
                         & Selected clips from RGB stream 214-1
                         & Egocentric interaction, indoor
                         & Camera and rigid-object world poses, boxes, and visibility                                                                    \\
        \addlinespace[2pt]

        TACO V1
                         & Valid manipulation windows from allocentric recordings
                         & Fixed camera, indoor
                         & Calibrated camera extrinsics, object poses, and target localization                                                           \\
        \addlinespace[2pt]

        AV2
                         & Vehicle-mounted clips from \texttt{ring\_front\_center}
                         & Vehicle-mounted, outdoor
                         & Ego poses, sensor calibration, and world-referenced vehicle trajectories                                                      \\
        \bottomrule
    \end{tabularx}
    \endgroup
\end{table}

\myPara{Motion Reasoning in Video-Language Models}\label{subsec:2-2}%
Video-language models connect temporal visual representations with language reasoning through multimodal alignment and instruction tuning~\citep{tang2026videosurvey}.
InternVideo2, LLaVA-Video, Video-STaR, and TimeSuite improve temporal representation and video-language alignment~\citep{wang2024internvideo2,zhang2025llavavideo,zohar2025videostar,zeng2025timesuite}, while EgoVLP, LaViLa, and EgoVLPv2 focus on first-person video-language understanding~\citep{lin2022egovlp,zhao2023lavila,pramanick2023egovlpv2}. CE\textsuperscript{4}L learns continually across egocentric, exocentric, and ego-exo videos~\citep{yan2026ce4l}, and ArchGPT adapts large multimodal models to domain-specific visual understanding~\citep{wang2025archgpt}.
Meanwhile, MotionBench~\citep{hong2025motionbench}, CameraBench~\citep{lin2025camerabench}, and DSI-Bench~\citep{zhang2025dsibench} expose persistent limitations in fine-grained motion, camera behavior, and dynamic spatial reasoning.
Geometry, region cues, and fixed-reference supervision support motion reasoning~\citep{zhou2026dsr,yang2026rgpt,cho2026fourdpqa}, and MASS injects depth- and tracker-derived 3D signals into the VLM language space~\citep{wu2026mass}.
MoSDeR instead addresses \textbf{motion-source misattribution} by deriving query-conditioned camera/object factors from native visual tokens and routing them internally, without an external depth, motion, or trajectory model at inference.

\myPara{Grounded and Reliable Video-Language Reasoning}\label{subsec:2-3}%
VideoHallucer, EventHallusion, and VidHalluc assess unsupported entity, event, temporal, and scene predictions~\citep{wang2024videohallucer,zhang2024eventhallusion,li2025vidhalluc}, while MASH-VLM uses disentangled representations and OmniVCHall introduces decoding-time calibration~\citep{bae2025mash,xing2026omnivchall}.
Know-Show evaluates spatio-temporal grounded reasoning, and its GRAM plug-in augments decoding with attention-selected video tokens and explicit timestamps~\citep{sugandhika2025knowshow}. Language-embedded Gaussian splatting grounds open-vocabulary queries in the wild~\citep{wang2026langsplatw}, and referring segmentation adds camera-aware and geometry-aware alignment~\citep{tao2026carf,tao2026geocga}.
These strategies address representation or decoding-time grounding, whereas MoSDeR routes query-conditioned camera and object factors and composes them non-exclusively before answer generation.

\FloatBarrier

\section{Benchmark Construction}
\label{sec:bench}

\subsection{Source Datasets}
\label{subsec:bench-source-datasets}

We construct MoSA from selected recordings in Aria Digital Twin (ADT)~\citep{pan2023aria}, HOT3D~\citep{banerjee2025hot3d}, TACO V1~\citep{liu2024taco}, and Argoverse 2 (AV2)~\citep{wilson2021argoverse2}.
As summarized in \cref{fig:mosa-overview,tab:bench-sources}, these sources span complementary egocentric and allocentric viewpoints, indoor interactions, and vehicle-mounted outdoor scenes, with physical metadata distinguishing camera from target motion.
Inclusion requires timestamp-compatible camera calibration or poses, rigid-target trajectories or poses, and an auditable target track throughout the sampled window under a consistent, source-independent eligibility procedure.

\FloatBarrier

\subsection{Sample and Target Selection}
\label{subsec:bench-sample-selection}

Each sample corresponds to a single queried target and contains
20 temporally ordered RGB frames, timestamps, and a bounding-box track.
Multiple targets within the same video window can yield separate samples.
The sampled frames span approximately 1.5\,s for ADT and TACO,
1.0 or 2.0\,s for HOT3D, and 2.5\,s for AV2.
We include only targets with rigid-body annotations, excluding
non-rigid people and animals as well as locally articulated cases.
At inference, the supplied boxes specify the queried target.
No ground-truth answers or motion-state labels are provided to any of the compared methods,
and no visual markers are drawn on the input frames.

\FloatBarrier

\subsection{Motion-Source Annotation}
\label{subsec:bench-annotation}

Camera and target-object motion are labeled as two non-exclusive binary factors relative to the fixed scene.
Their combinations define four motion states, namely \texttt{neither}, \texttt{camera\_only}, \texttt{object\_only}, and \texttt{both}.
Labels are derived and cached during preprocessing using source-specific native-window statistics.
\cref{tab:bench-motion-criteria} summarizes the annotation criteria.

ADT, HOT3D, and AV2 use separate stationary and moving thresholds, and intermediate cases are excluded to reduce ambiguity.
ADT measures motion extent relative to the first valid pose.
HOT3D uses accumulated path length divided by duration.
TACO retains inherited \texttt{object\_only} labels from valid manipulation windows recorded under a fixed-camera constraint.

Exported positions use meters, and orientations use xyzw unit quaternions.
ADT RGB-camera poses combine device trajectories with camera calibration, while motion labels retain the source world-device reference point.
HOT3D uses native world poses.
TACO camera poses are obtained by inverting the supplied world-to-camera extrinsics.
AV2 combines ego poses with sensor calibration, using linear interpolation for position and spherical linear interpolation for orientation to align physical annotations with RGB timestamps at every selected video frame.

The exported 20-point pose sequences support temporal alignment and auditing, while MoSDeR uses the resulting states and language supervision throughout source-factor training.

\begin{table}[!htbp]
    \centering
    \caption{\textbf{Source-specific motion-label criteria.}
        Stationary and moving conditions are evaluated separately, and intermediate cases are excluded.
        HOT3D and AV2 target labels use translation criteria.
        TACO retains inherited labels under fixed-camera valid-manipulation constraints.}
    \label{tab:bench-motion-criteria}
    \begingroup
    \small
    \setlength{\tabcolsep}{4pt}
    \renewcommand{\arraystretch}{1.15}
    \begin{tabularx}{\linewidth}{@{}ll>{\raggedright\arraybackslash}X>{\raggedright\arraybackslash}X@{}}
        \toprule
        \textbf{Dataset} & \textbf{Factor}                                                                                                            & \textbf{Stationary condition} & \textbf{Moving condition} \\
        \midrule
        ADT              & Camera
                         & Translation extent $\leq$\,0.02\,m\newline\textbf{and} rotation extent $\leq$\,2\textdegree
                         & Translation extent $\geq$\,0.05\,m\newline\textbf{or} rotation extent $\geq$\,5\textdegree                                                                                                    \\

                         & Object
                         & Translation extent $\leq$\,0.01\,m\newline\textbf{and} rotation extent $\leq$\,1\textdegree
                         & Translation extent $\geq$\,0.05\,m\newline\textbf{or} rotation extent $\geq$\,5\textdegree                                                                                                    \\
        \addlinespace[4pt]

        HOT3D            & Camera
                         & Translation path/duration $\leq$\,0.005\,m/s\newline\textbf{and} rotation path/duration $\leq$\,0.5\textdegree/s
                         & Translation path/duration $\geq$\,0.01\,m/s\newline\textbf{or} rotation path/duration $\geq$\,1\textdegree/s                                                                                  \\

                         & Object
                         & World-translation path/duration $\leq$\,0.0025\,m/s
                         & World-translation path/duration $\geq$\,0.005\,m/s                                                                                                                                      \\
        \addlinespace[4pt]

        TACO V1          & Camera
                         & Fixed allocentric-camera constraint
                         & Not included in the selected subset                                                                                                                                                    \\

                         & Object
                         & Not included in the selected subset
                         & Inherited object-only labels from valid manipulation windows                                                                                                                           \\
        \addlinespace[4pt]

        AV2              & Camera
                         & Net displacement $\leq$\,0.15\,m\newline\textbf{and} path length $\leq$\,0.25\,m\newline\textbf{and} rotation $\leq$\,2\textdegree
                         & Net displacement $\geq$\,0.5\,m\newline\textbf{or} path length $\geq$\,0.75\,m\newline\textbf{or} rotation $\geq$\,5\textdegree                                                                \\

                         & Object
                         & Net displacement $\leq$\,0.25\,m\newline\textbf{and} path length $\leq$\,0.4\,m
                         & Net displacement $\geq$\,1\,m\newline\textbf{or} path length $\geq$\,1.2\,m                                                                                                              \\
        \bottomrule
    \end{tabularx}
    \endgroup
\end{table}

\FloatBarrier

\subsection{Query and Answer Construction}
\label{subsec:bench-qa-construction}

A fixed source-learning instruction requests Camera, Object, State, and Description. The first two encode binary factors, State their combination, and Description canonical supervision.

Each target-level sample receives one camera, object, or state-selection question.
Camera/object questions use yes/no answers, while state questions use four alternatives. Wording, option order, and answers derive deterministically from physical labels.
Each validation/test set contains 400 questions per family and 100 per state–family combination by construction.

\begin{quote}
    \begin{minipage}{\linewidth}
        \small
        \textbf{Fixed source-learning instruction.}

        \texttt{Analyze the motion source in this 20-frame video for the queried target specified by the target-box track.
            Distinguish camera motion from target-object motion.
            Respond using exactly four lines: Camera, Object, State, Description.}
    \end{minipage}
\end{quote}

\begin{table}[!htbp]
    \centering
    \caption{\textbf{Canonical source-state supervision.}
        Descriptions are fixed English supervision targets.
        Predictions are generated by the model rather than populated from ground-truth labels.}
    \label{tab:bench-canonical-answers}
    \begingroup
    \small
    \setlength{\tabcolsep}{5pt}
    \renewcommand{\arraystretch}{1.15}
    \begin{tabularx}{\linewidth}{@{}lll>{\raggedright\arraybackslash}X@{}}
        \toprule
        \textbf{State} & \textbf{Camera}                                               & \textbf{Object} & \textbf{Description} \\
        \midrule
        \texttt{neither}
                       & \texttt{static}
                       & \texttt{static}
                       & the camera and queried target remain stationary.                                                       \\
        \addlinespace[2pt]

        \texttt{camera\_only}
                       & \texttt{moving}
                       & \texttt{static}
                       & the camera moves while the queried target remains stationary.                                          \\
        \addlinespace[2pt]

        \texttt{object\_only}
                       & \texttt{static}
                       & \texttt{moving}
                       & the queried target moves while the camera remains stationary.                                          \\
        \addlinespace[2pt]

        \texttt{both}
                       & \texttt{moving}
                       & \texttt{moving}
                       & both the camera and queried target move.                                                               \\
        \bottomrule
    \end{tabularx}
    \endgroup
\end{table}

\subsection{Quality Control and Filtering}
\label{subsec:bench-quality-control}

Quality control covers provenance, valid poses, temporal coverage, rigid targets, RGB decoding and order, box validity, visibility, and label ambiguity, and source-specific criteria appear in \cref{tab:bench-filtering}.
Functional tests verify data and evaluator consistency, including input invariance to ground-truth changes. Audits combine metadata checks, sampled decoding, and targeted file inspection.

\begin{table}[!htbp]
    \centering
    \caption{\textbf{Source-specific quality-control criteria.}
        The scope column identifies the records to which each set of criteria applies during source-specific benchmark filtering and verification.}
    \label{tab:bench-filtering}
    \begingroup
    \small
    \setlength{\tabcolsep}{5pt}
    \renewcommand{\arraystretch}{1.15}
    \begin{tabularx}{\linewidth}{@{}>{\raggedright\arraybackslash}m{0.19\linewidth}>{\raggedright\arraybackslash}X@{}}
        \toprule
        \textbf{Scope} & \textbf{Verified criteria}                                                                                                                                                                                                          \\
        \midrule
        Inherited ADT
                       & At least 3 pose observations, maximum pose gap $\leq$\,0.15\,s, box visibility $\geq$\,0.5, visible-frame fraction $\geq$\,0.7, and box-area fraction $\geq$\,0.01. Ambiguous rotation-only cases involving symmetric objects are excluded. \\
        \addlinespace[4pt]

        New ADT test
                       & All 20 selected RGB frames require qualified target boxes, with nearest box-to-image timestamp discrepancy $\leq$\,0.5\,ms.                                                                                                               \\
        \addlinespace[4pt]

        HOT3D
                       & Predicted target visibility $\geq$\,0.7 in every original observation frame, mean amodal box-area fraction $\geq$\,0.003, in-image box fraction $\geq$\,0.95, and consecutive source frames and target-pose coverage.                      \\
        \bottomrule
    \end{tabularx}
    \endgroup
\end{table}

\FloatBarrier

\subsection{Dataset Splits and Statistics}
\label{subsec:bench-splits}

MoSA contains 7,400 target-level samples divided into training, validation, and test partitions, with equal support for the four motion states within each split.
\cref{tab:bench-splits} reports source counts, state balance, and the physical-window and acquisition-group totals.
Multiple targets and overlapping windows are allowed within a split.
Cross-split audits find no overlap in sample identities, physical windows, sequences, acquisition groups, ADT activity families, or exact frame content.
Motion-state balance is enforced globally, with exactly 1,250/300/300 samples per state in the training/validation/test sets.
Individual source datasets need not contain all four states because of their physical acquisition settings.
Source identity is never provided as an explicit prompt field.
Training uses iterative proportional fitting to target ADT/HOT3D/TACO/AV2 marginals of 35/15/15/35\% and equal state marginals.
Within each source–state group, physical windows receive equal total sampling mass, and \cref{tab:mosa-main-results} reports source-wise results across all three backbones.

\begin{table}[!htbp]
    \centering
    \caption{\textbf{Dataset composition and sampling units.}
        Target-level sample counts are not counts of independent videos.
        Physical-window and acquisition-group totals are reported for each split.}
    \label{tab:bench-splits}
    \begingroup
    \small
    \setlength{\tabcolsep}{6pt}
    \renewcommand{\arraystretch}{1.15}
    \begin{tabular}{@{}lrrr@{}}
        \toprule
        \textbf{Source or counting unit} & \textbf{Train} & \textbf{Validation} & \textbf{Test}  \\
        \midrule
        ADT targets                      & 2,825          & 480                 & 480            \\
        HOT3D targets                    & 346            & 66                  & 66             \\
        TACO targets                     & 900            & 174                 & 174            \\
        AV2 targets                      & 929            & 480                 & 480            \\
        \midrule
        \textbf{Total target-level samples}
                                         & \textbf{5,000} & \textbf{1,200}      & \textbf{1,200} \\
        Samples per motion state
                                         & 1,250          & 300                 & 300            \\
        Distinct physical windows
                                         & 3,577          & 943                 & 647            \\
        Acquisition groups
                                         & 96             & 40                  & 34             \\
        \bottomrule
    \end{tabular}
    \endgroup
\end{table}

\subsection{Evaluation Protocol}
\label{subsec:bench-evaluation}

Mixed-QA evaluation assigns one camera, object, or state-selection question to each target-level sample.
All compared methods receive the same ordered 20 RGB frames, normalized target-box track, and assigned QA question with identical option order.
Each method returns one yes/no answer or option letter, which is scored by the same answer normalization and correctness rule.
\cref{tab:bench-mixed-qa} summarizes this matched evaluation protocol.
Invalid outputs are counted as errors and reported separately.
The release evaluator uses 1,000 acquisition-group bootstrap resamples stratified by source by default.
Supplementary paired ablations use 2,000 source-weight-preserving group resamples with seed 20260917 for the reported uncertainty estimates.

\begin{table}[!htbp]
    \centering
    \caption{\textbf{Common mixed-QA evaluation configuration.}
        All methods receive identical external inputs and the same answer evaluator, and methods differ only in how they process these inputs.}
    \label{tab:bench-mixed-qa}
    \begingroup
    \small
    \setlength{\tabcolsep}{4pt}
    \renewcommand{\arraystretch}{1.15}
    \begin{tabularx}{\linewidth}{@{}l>{\raggedright\arraybackslash}X@{}}
        \toprule
        \textbf{Component}
         & \textbf{Shared configuration for all compared methods}                                               \\
        \midrule
        Video input
         & The same 20 ordered RGB frames with backbone-native image preprocessing.                             \\
        Target specification
         & The same normalized xyxy box track identifies the queried target for every method.                  \\
        Question input
         & The same assigned camera-motion, object-motion, or state-selection question, including option order. \\
        Required answer
         & One yes/no answer or one option letter (A--D), according to the assigned question.                   \\
        Scoring
         & The same answer normalization and exact correctness rule, and invalid outputs count as errors.           \\
        Excluded information
         & Camera poses, object trajectories, source labels, and ground-truth motion states.                    \\
        \bottomrule
    \end{tabularx}
    \endgroup
\end{table}

\section{Additional Empirical Analysis}
\label{sec:additional-empirical-analysis}

\begin{figure}[t]
    \centering
    \includegraphics[width=\linewidth]{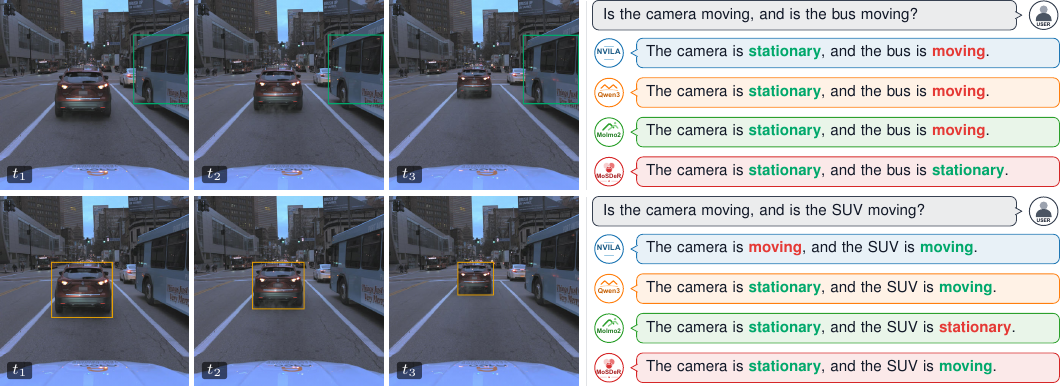}
    \caption{\textbf{Qualitative target-switch result on an AV2 video.}
        The two panels use the same AV2 frames but switch the queried target from the
        stationary bus (top) to the moving SUV (bottom), while the camera remains
        stationary in both queries.
        Green text denotes a correct factor judgment and red text an incorrect
        judgment.
        In this example, every baseline makes a source-attribution error for at
        least one target, whereas MoSDeR correctly preserves the camera state and
        updates the target state after the query switch, matching both ground-truth
        source labels for both queries.}
    \label{fig:additional-target-switch}
\end{figure}

\subsection{Diagnostic Data and Evaluation Protocol}
\label{subsec:additional-diagnostic-protocol}

We distinguish camera motion relative to the scene from motion of the queried target relative to the scene, and their binary combination defines neither, camera-only, object-only, and both.
The natural-video diagnostics comprise 240 balanced queries from 127 AV2 sequences and 89 HOT3D queries from 32 physical windows, including 21 same-video target-switch pairs.
AV2 supports state-balanced driving diagnostics, while HOT3D holds the video fixed across target changes to test camera-answer invariance and target-dependent judgments across both sources.

The two natural-data sources serve complementary roles. AV2 supplies the state-balanced driving diagnostic and the qualitative example in \cref{fig:additional-target-switch}, whereas HOT3D supplies the 21 same-video target-switch pairs.
Both also contribute to MoSA, aligning the motivating analysis with benchmark domains while retaining their distinct diagnostic protocols.

Supplementary analyses separate probes of recoverability, native-margin interventions, and matched tests of cross-source interactions, and four-state accuracy requires both source labels.

\subsection{Qualitative AV2 Target-Switch Result}
\label{subsec:additional-target-switch}

\cref{fig:additional-target-switch} shows the same AV2 video queried for two
targets~\citep{wilson2021argoverse2}.
The visual evidence and camera state remain fixed while target identity and
motion state change.

\FloatBarrier

This pair exposes two query-binding failures.
For the stationary bus, all three baselines preserve the camera judgment but misclassify target motion. With the moving SUV, Qwen3 recovers both factors, NVILA changes the camera judgment incorrectly, and Molmo2 fails to update the target judgment.
MoSDeR instead preserves the camera state while changing the target state with the query.

\subsection{Robustness of Partial Source-Information Recoverability}
\label{subsec:additional-recoverability}

\subsubsection{Holding Out Content Factors}
\label{subsubsec:additional-factor-holdouts}

To test whether recoverability depends on familiar content, we evaluate probes under separate holdouts of target assets, camera-motion programs, target-motion programs, and backgrounds.
Each condition withholds one family rather than all four simultaneously, and the probes predict camera and target motion rather than asset or background identity under every condition.

\begin{figure}[!htbp]
    \centering
    \includegraphics[width=0.6\linewidth]{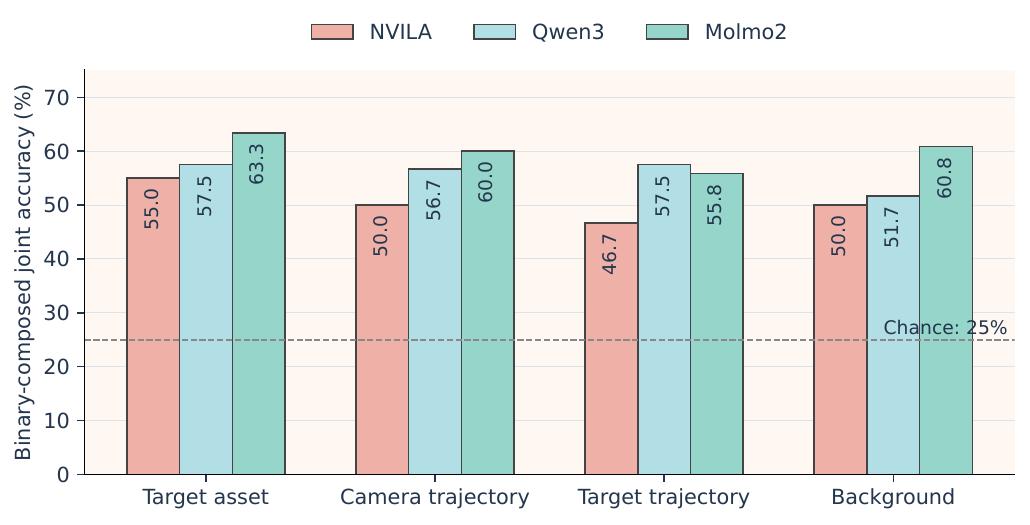}
    \caption{\textbf{Source-information recoverability under factor-family holdouts.}
        Each group withholds a target-asset, camera-trajectory, target-trajectory, or background family from probe fitting.
        Bars report four-state accuracy for probes on frozen model representations.
        Factors are held out separately.
        The dashed line marks the 25\% uniform-guessing reference.
        Only point estimates are reported because uncertainty intervals were not measured for this diagnostic.}
    \label{fig:additional-content-holdouts}
\end{figure}

\begin{samepage}
    Across the three models and four holdouts, four-state accuracy ranges from 46.7\% to 63.3\%, above the 25\% uniform reference (see \cref{fig:additional-content-holdouts}).
    Source information therefore remains partially recoverable when individual content-factor families are withheld from probe fitting.
\end{samepage}

\subsubsection{Simultaneous Content Isolation}
\label{subsubsec:additional-strict-content}

A complementary strict-content diagnostic simultaneously separates scene assets, backgrounds, camera programs, object programs, and base scenes between training and held-out testing.
Its 100 base units are split into 60 training, 20 validation, and 20 test units, with four motion conditions per unit.
Thus, the test set contains 80 cases.
Ridge regularization is selected using validation data from a fixed five-value grid.
We additionally report the recorded reference interval from 100 label permutations rather than relying only on the nominal 25\% chance level (see \cref{tab:additional-strict-content}).

\begin{table}[!htbp]
    \centering
    \caption{\textbf{Probe results under simultaneous content isolation.}
        Accuracy intervals resample base units, whereas the permutation interval
        summarises label-permuted controls rather than uncertainty in observed probe
        accuracy estimates for the evaluated models and held-out units.}
    \label{tab:additional-strict-content}
    \begingroup
    \small
    \setlength{\tabcolsep}{5pt}
    \renewcommand{\arraystretch}{1.18}
    \begin{tabular}{@{}
        >{\raggedright\arraybackslash}m{0.13\linewidth}
        >{\centering\arraybackslash}m{0.23\linewidth}
        >{\centering\arraybackslash}m{0.17\linewidth}
        >{\centering\arraybackslash}m{0.25\linewidth}@{}}
        \toprule
        \textbf{Model}
               & \shortstack{\textbf{Four-state acc. (\%)}                              \\\textbf{[95\% CI]}}
               & \shortstack{\textbf{Permutation}                                       \\\textbf{mean (\%)}}
               & \shortstack{\textbf{Permutation reference}                             \\\textbf{interval (\%)}} \\
        \midrule
        NVILA  & 53.75\;[48.75, 58.75]                    & 24.36 & [5.59, 42.50] \\
        Qwen3  & 50.00\;[50.00, 50.00]                    & 28.39 & [5.53, 55.06] \\
        Molmo2 & 56.25\;[51.25, 62.50]                    & 25.84 & [1.25, 47.56] \\
        \bottomrule
    \end{tabular}
    \endgroup
\end{table}

NVILA and Molmo2 achieve four-state accuracies above the upper endpoints of their recorded permutation reference intervals, whereas Qwen3's 50.0\% score remains within its interval.
Source information is therefore recoverable under strict content isolation for some models, although the evidence varies across families and supports partial rather than universal linear decodability.

\FloatBarrier
\subsection{Selective Effects of Internal Source Interventions}
\label{subsec:additional-source-interventions}

\subsubsection{Intervention Construction and Measurement}
\label{subsubsec:additional-intervention-construction}

\begin{sloppypar}
    We use matched counterfactual videos to construct additive source components at a specified language-model layer.
    Let $h_{00}$, $h_{10}$, $h_{01}$, and $h_{11}$ denote hidden states for neither, camera-only, object-only, and both-motion conditions under the same question.
    The camera component is $h_{10}-h_{00}$, and the object component is $h_{01}-h_{00}$.
    To add object motion, we patch $h_{10}$ with $h_{10}+(h_{01}-h_{00})$, and to remove it, we patch $h_{11}$ with $h_{11}-(h_{01}-h_{00})$.
    Camera interventions are defined analogously.
    These components come from matched hidden-state differences rather than fitted probe weights or any parameters learned from diagnostic labels.
\end{sloppypar}

Interventions modify hidden activations during a forward pass.
Model weights and the question are unchanged.
Patching is restricted to the specified layer and token positions, and subsequent computation proceeds normally.
Because constructing a component uses matched counterfactual videos, this is a privileged diagnostic rather than a deployable video-only inference procedure.

We measure the first-answer-token margin, $\operatorname{logit}(\mathrm{Yes})-\operatorname{logit}(\mathrm{No})$.
For each relevant source, add and remove operations are signed according to the expected direction of change and averaged within a base unit.
A random-direction control uses the same $L_2$ norm and patch scope.
A second control measures the absolute margin change caused by interventions on the other source while holding the question fixed.
The two contrasts are therefore the relevant signed effect minus the signed random-control effect, and the relevant signed effect minus the absolute other-source effect.
Selectivity requires the lower endpoints of both 95\% bootstrap intervals to exceed zero.
The diagnostic uses 30 base units, and the intervals are computed from unit-level effects throughout the analysis.

\begin{table}[!htbp]
    \centering
    \caption{\textbf{Internal locations used for source interventions.}
        Each row pairs a relative language-model depth with the hidden-state token
        positions modified at that location.}
    \label{tab:additional-intervention-sites}
    \small
    \begingroup
    \setlength{\tabcolsep}{4pt}
    \renewcommand{\arraystretch}{1.15}
    \begin{tabular}{@{}lc@{}}
        \toprule
        \textbf{Relative language-model depth} & \textbf{Hidden states modified} \\
        \midrule
        25.0\%                                 & All video-token positions       \\
        50.0\%                                 & All video-token positions       \\
        50.0\%                                 & The final input-token position  \\
        87.5\%                                 & The final input-token position  \\
        \bottomrule
    \end{tabular}
    \endgroup
\end{table}

\subsubsection{Layer Depth and Token Scope}
\label{subsubsec:additional-intervention-sites}

\cref{tab:additional-intervention-sites} lists four internal locations.
Relative depth indexes the language-model stack rather than video time.
For a model with $L$ layers, the zero-based layer is $\lceil \mathrm{depth}\times L\rceil-1$.

\begin{figure}[!htbp]
    \centering
    \includegraphics[width=\linewidth]{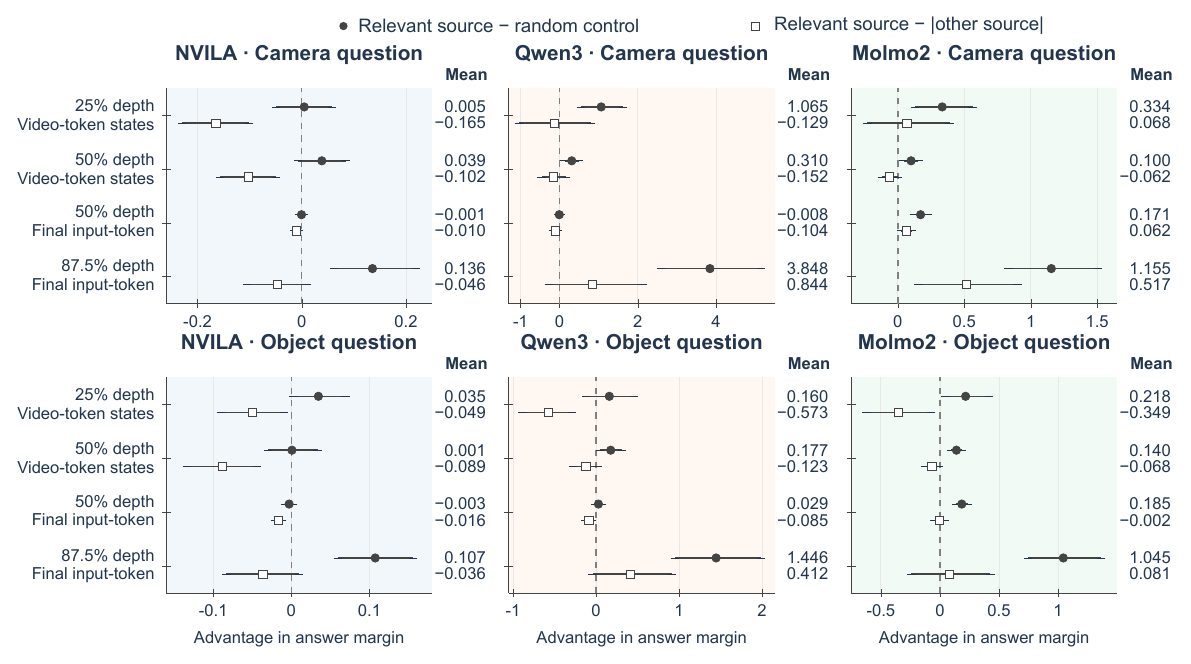}
    \caption{\textbf{Selectivity of additive hidden-state source interventions.}
        Vertical labels specify intervention depth and token scope.
        Filled circles and open squares show answer-margin advantages over norm-matched random and absolute other-source effects, respectively.
        Bars denote 95\% bootstrap CIs, and adjacent values are means.
        Both CIs must exceed zero for selectivity.}
    \label{fig:additional-source-interventions}
\end{figure}

The final input token is the last position of the tokenized prompt before answer generation.
These scopes identify internal activations and do not mean replacing the video frames or rewriting the prompt text.
The 50\%-depth video-token condition is included in the full location scan rather than plotted again as a separate experiment.
\cref{fig:additional-source-interventions} reports the full scan.

Molmo2 exhibits camera-selective effects at the final input-token position at 50\% and 87.5\% layer depth.
The remaining tested camera/object combinations do not satisfy both selectivity criteria, and reliable object-selective effects are not established across model families.
Thus, although source information can be partially recovered, additive interventions do not provide consistent evidence that it is used source-selectively by the native decoder.
This result does not rule out nonlinear source representations or source-selective effects at other untested locations or layers.

\begin{figure}[!htbp]
    \centering
    \includegraphics[width=\linewidth]{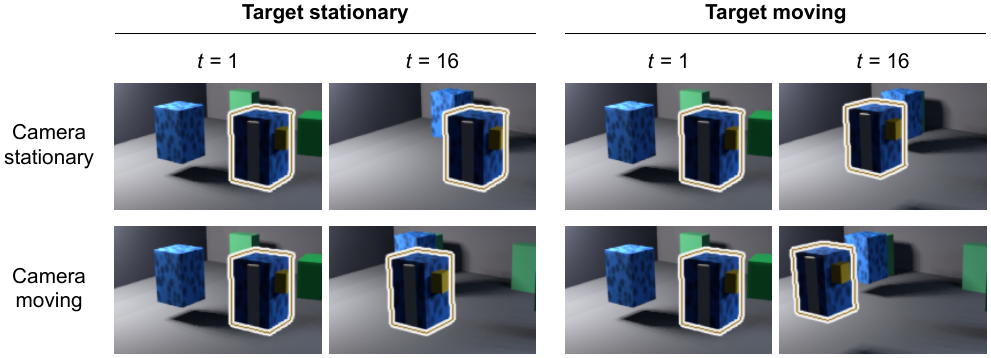}
    \caption{\textbf{Matched inputs for the interaction diagnostic.}
        Four variants of the same base scene isolate camera motion, target motion, their concurrence, and the no-motion control.
        Displayed frames and target contours are taken from the rendered data.
        Matching the scene construction enables within-unit comparisons of answer evidence across motion conditions.}
    \label{fig:additional-matched-motion}
\end{figure}

\FloatBarrier
\begin{samepage}
    \subsection{Matched Motion Interactions and Interpretation Boundaries}
    \label{subsec:additional-motion-interactions}

    \subsubsection{Four-Condition Construction and Interaction Estimand}
    \label{subsubsec:additional-factorial-design}

    For each base scene, we construct four matched videos by varying camera and target motion while keeping the underlying scene construction fixed.
    We denote these conditions by $V_{00}$ (neither), $V_{10}$ (camera-only), $V_{01}$ (object-only), and $V_{11}$ (both).
    \cref{fig:additional-matched-motion} presents the rendered inputs and target contours as experimental controls rather than model-performance results.
\end{samepage}

For camera- and object-question answer margins $m_c$ and $m_o$, respectively,
we define standardized interactions that measure how each source changes the
other source's incremental evidence:
\begin{equation}
    \begin{aligned}
        \mathcal{I}_c
         & = \frac{[m_c(V_{11})-m_c(V_{01})]-[m_c(V_{10})-m_c(V_{00})]}{\sigma_c}, \\
        \mathcal{I}_o
         & = \frac{[m_o(V_{11})-m_o(V_{10})]-[m_o(V_{01})-m_o(V_{00})]}{\sigma_o},
    \end{aligned}
    \label{eq:additional-standardized-interactions}
\end{equation}
\begin{sloppypar}
    where $\sigma_c$ and $\sigma_o$ are the corresponding model/task margin standard deviations over the four-condition observations.
    A negative interaction indicates that the evidence increment associated with one source is smaller when the other source is also moving.
    It is not an accuracy difference and does not, by itself, identify a particular neural mechanism in the evaluated model under this diagnostic.
\end{sloppypar}

\subsubsection{Independent-Content Replication}
\label{subsubsec:additional-interaction-replication}

\begin{table}[!htbp]
    \centering
    \caption{\textbf{Non-additive source interactions under concurrent motion.}
        Each row reports the standardized interaction for the corresponding source-question answer margin.
        All six intervals lie below zero in the first construction, and five of six do so in the independent construction.
        Only the independent NVILA object interval crosses zero, and values are rounded
        to three decimal places.}
    \label{tab:additional-motion-interactions}
    \small
    \begingroup
    \setlength{\tabcolsep}{4pt}
    \renewcommand{\arraystretch}{1.15}
    \begin{tabular}{@{}
        >{\raggedright\arraybackslash}m{0.10\linewidth}
        >{\raggedright\arraybackslash}m{0.08\linewidth}
        >{\centering\arraybackslash}m{0.30\linewidth}
        >{\centering\arraybackslash}m{0.32\linewidth}@{}}
        \toprule
        \textbf{Model}
               & \textbf{Source}
               & \shortstack{\textbf{First construction}                                                                 \\\textbf{Effect [95\% CI]}}
               & \shortstack{\textbf{Independent construction}                                                           \\\textbf{Effect [95\% CI]}} \\
        \midrule
        NVILA  & Camera                                        & $-$0.593\;[$-$0.924, $-$0.294] & $-$0.489\;[$-$0.843, $-$0.145] \\
               & Object                                        & $-$0.340\;[$-$0.542, $-$0.150] & $-$0.087\;[$-$0.281, \phantom{$-$}0.108]  \\
        \addlinespace[4pt]
        Qwen3  & Camera                                        & $-$0.625\;[$-$0.861, $-$0.415] & $-$0.619\;[$-$0.806, $-$0.435] \\
               & Object                                        & $-$0.382\;[$-$0.663, $-$0.122] & $-$0.397\;[$-$0.698, $-$0.108] \\
        \addlinespace[4pt]
        Molmo2 & Camera                                        & $-$0.282\;[$-$0.530, $-$0.042] & $-$0.264\;[$-$0.458, $-$0.080] \\
               & Object                                        & $-$0.891\;[$-$1.219, $-$0.591] & $-$0.783\;[$-$1.094, $-$0.468] \\
        \bottomrule
    \end{tabular}
    \endgroup
\end{table}

Both constructions contain 30 base units with four conditions each.
The second construction is disjoint from the first in decoded visual content.
Its answer-margin analysis was specified after the first result, so it is an independent-content replication, not an untouched preregistered confirmation.
The second construction also supports probe experiments, but those probes do not use the answer margins or questions analysed here.
\cref{tab:additional-motion-interactions} reports estimates and intervals for both constructions under the same reporting convention used throughout this analysis.

\subsubsection{Single-Source Competence Check}
\label{subsubsec:additional-single-source-competence}

\begin{figure}[!htbp]
    \centering
    \includegraphics[width=0.8\linewidth]{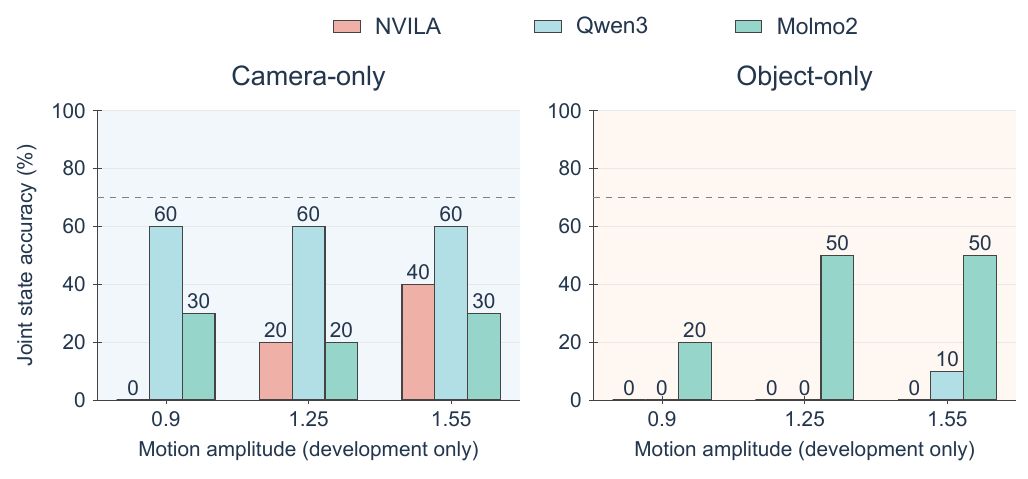}
    \caption{\textbf{Development-set check of single-source competence.}
        Left and right panels report exact state accuracy for camera-only and object-only conditions, respectively, across three motion amplitudes.
        Each amplitude uses 10 base units.
        The dashed line marks the prespecified 70\% competence threshold, and these are development diagnostics, not main-benchmark scores.}
    \label{fig:additional-single-source-competence}
\end{figure}

To assess whether interaction failures can be attributed specifically to combining already-mastered source judgments, we additionally audit single-source conditions on a development set.
Three motion amplitudes (0.9, 1.25, and 1.55) are evaluated using 10 base units per amplitude.
Camera-only and object-only performance uses exact state accuracy, which requires correctly identifying both sources.
\cref{fig:additional-single-source-competence} shows the prespecified 70\% competence threshold.

The tested configurations do not reach the prespecified competence threshold.
Therefore, the negative interactions cannot be attributed specifically to a failure to compose otherwise mastered single-source judgments.
The supported conclusion is narrower. Source-specific answer evidence combines non-additively under concurrent motion in the tested matched conditions.
This check constrains the interpretation of the interaction result without changing the measured interaction effects.

\FloatBarrier

\section{Additional Implementation Details}
\label{sec:implementation-details}

\subsection{Backbone Instantiations}
\label{subsec:implementation-backbones}

We use the short model names established in the \hyperref[subsec:3-2]{Diagnostic Setup} throughout the main text and result tables.
The 7B and 8B designations are nominal released-model scales rather than exact loaded-parameter counts. For reproducibility, \cref{tab:backbone-instantiations} records each checkpoint and revision, loaded parameter count, and MoSDeR-optimized parameter count used in all experiments.

\begin{table}[!htbp]
    \centering
    \caption{\textbf{Backbone instantiations and parameter scales.}
        Parameter counts follow the model implementations and checkpoint revisions used in all of our experiments.}
    \label{tab:backbone-instantiations}
    \begingroup
    \small
    \setlength{\tabcolsep}{4pt}
    \renewcommand{\arraystretch}{1.15}
    \begin{tabularx}{\linewidth}{@{}l>{\raggedright\arraybackslash}X>{\centering\arraybackslash}m{0.11\linewidth}>{\centering\arraybackslash}m{0.15\linewidth}>{\centering\arraybackslash}m{0.16\linewidth}@{}}
        \toprule
        \textbf{Short name}
         & \textbf{Exact checkpoint and revision}
         & \textbf{Nominal scale}
         & \textbf{Loaded parameters}
         & \textbf{MoSDeR trainable}              \\
        \midrule
        NVILA
         & NVILA-Lite-8B~\texttt{ea3c8b6d50a4}
         & 8B
         & 8,087,063,152
         & 2,572,576 (0.0318\%)           \\
        Qwen3
         & Qwen3-VL-8B-Instruct ~\texttt{0c351dd01ed8}
         & 8B
         & 8,767,123,696
         & 2,982,176 (0.0340\%)           \\
        Molmo2
         & Molmo2-O-7B~\texttt{784410650d12}
         & 7B
         & 7,760,786,896
         & 3,014,944 (0.0388\%)           \\
        \bottomrule
    \end{tabularx}

    \par\smallskip
    \begin{minipage}{\linewidth}
        \small
        Loaded parameters count the original VLM backbone,
        excluding added MoSDeR modules.
        MoSDeR trainable counts the union of distinct parameters
        optimized across source factorization, shared adaptation,
        and residual refinement, rather than the parameters
        updated simultaneously in any single stage.
        Percentages are relative to the loaded backbone parameters.
        The separately fitted, then frozen allocator is excluded, with
        458,817 parameters for NVILA and 524,353 for Qwen3 and Molmo2, and
        checkpoint revisions use 12-character prefixes.
    \end{minipage}
    \endgroup
\end{table}

\subsection{Module Instantiation}
\label{subsec:implementation-modules}

The implementation preserves each VLM's native visual tokenization and language decoding interfaces.
The query-conditioned allocator projects frozen question embeddings and visual tokens into a shared matching space, combines normalized similarity with a learned visual bias, and predicts $M_q$.
Sparse target-box occupancy provides balanced binary supervision, after which the allocator is frozen for every later stage.
The allocator averages the frozen embeddings of the question tokens into $e_q$, normalizes $e_q$ and every visual token with LayerNorm, and projects both with bias-free linear maps $W_q$ and $W_v$ into a shared space with $d_k={}$64. For every frame with a valid target box, the box is projected onto the visual grid, and the fraction of each cell it covers is the soft label. Balanced binary cross-entropy normalizes the target and background terms within each frame and averages them over annotated frames, so small targets are not swamped by background. Only $W_q$, $W_v$, $w_b$, and $b$ are updated, giving 524,353 parameters for the 4,096-dimensional inputs of Molmo2. The allocator never sees motion labels or answers. Because $M_q$ is soft and the context stream uses $1-M_q$, an imprecise mask shifts evidence between the streams rather than dropping it.

For each source $s\in\{o,c\}$, the temporal source module concatenates normalized features with first-order temporal differences.
The source-specific two-layer bottleneck MLP $P_s$ uses GELU activation, after which $T_s$ mixes the representation over time.
Camera and object pathways use separate parameters but aligned temporal indexing and output dimensions for subsequent composition.

Each factor enters through complementary interfaces. The visual interface broadcasts the aligned factor to its allocated token region, while the language interface modulates a dedicated low-rank decoder branch.
The bounded residual $\Delta_s$ is zero-initialized, so refinement starts from the preceding solution without an abrupt perturbation during the subsequent optimization stage.

\subsection{Stagewise Parameter Updates}
\label{subsec:implementation-stages}

Training separates semantic grounding from later task adaptation.
First, balanced occupancy supervision fits the query-conditioned allocator, while the question representation remains frozen, and the fitted allocator is held fixed thereafter.
Second, source-factor grounding activates only the pathway associated with the supervised source and optimizes its temporal adapter, conditional decoder branch, and visual injection using \cref{eq:factor-loss}.
Third, the grounded source components are frozen while the shared language branch is trained with the field-balanced objective in \cref{eq:generation-loss}.

Residual refinement is deliberately isolated from the preceding stages.
All previously learned parameters remain fixed, and only $\gamma_s$ and $R_s$ in \cref{eq:bounded-refinement} are optimized.
During downstream adaptation, the temporal source modules, source-conditioned decoder factors and gates, shared language branch, and explicit residual modules are jointly updated using \cref{eq:qa-loss}.
The base VLM, fitted allocator, and factor intercepts remain frozen.
Source-supervised rehearsal preserves the learned camera and object organization throughout downstream adaptation on the OmniVCHall benchmark.

\subsection{Reproducibility and Comparison Protocol}
\label{subsec:implementation-configuration}

\myPara{Common Comparison Controls}
Within each family, trained methods share the raw VLM and ordered MoSA split, and all methods use the matched task information, answer space, and evaluator in \cref{tab:bench-mixed-qa}.
Budget-matched fine-tuning applies LoRA with rank 32, $\alpha={}$32, and no dropout to the query, key, value, and output projections of decoder layers 23--26 for NVILA and 31--34 for Qwen3, and to the fused attention input and output projections of blocks 27--30 for Molmo2 (zero-based indices). Only the LoRA adapter weights are updated during training.

\myPara{Method-Faithful Reproductions}
For 4DP-QA~\citep{cho2026fourdpqa} and 4D-RGPT~\citep{yang2026rgpt}, we construct backbone-specific MoSA reproductions with separate runs for every backbone. Each uses the same split, target specification, answer space, and scoring as MoSDeR while retaining the method's defining architecture and training protocol, and pretrained components retain their original roles within each method rather than serving as transferred task-specific checkpoints.

\myPara{Downstream Baseline}
On OmniVCHall, we follow public TriCD~\citep{xing2026omnivchall} and its perturbation design. All methods share inputs, decoding, and evaluation under the official protocol.

\myPara{Reproducibility Scope}
\cref{tab:backbone-instantiations} lists backbones, and \cref{subsec:implementation-modules,subsec:implementation-stages} define modules and update scope. Shared task settings follow the common protocol, while every method retains its own backbone-native preprocessing and tokenization pipeline.

\subsection{Inference Interface}
\label{subsec:implementation-inference}

For general video-language reasoning, inference uses only the original video and language query.
The learned allocator replaces box-derived assignments, after which the temporal source modules, visual injection, and conditional decoder branches execute within a single forward generation path.
No physical trajectories, source labels, or intermediate source states are required.
For controlled MoSA evaluation, MoSDeR instantiates $M_q$ from the common target-box track, which identifies the queried target without exposing trajectories, source labels, or answers.

\FloatBarrier

\section{Additional Experimental Results}
\label{sec:additional-experimental-results}

\subsection{Within-Source Motion-State Analysis}

To test whether cross-dataset motion-state correlations explain the MoSA results, we evaluate Molmo2 methods state-wise on the AV2 subset, where all four states occur within one dataset.

\begin{table}[!ht]
    \centering
    \caption{\textbf{Within-source motion-state analysis on AV2~(MoSA) with Molmo2.}
    Overall pools all samples, Macro averages the four motion states, and Std and Min are the standard deviation and minimum of the state-wise accuracies. Bold marks the best value in each column.}
    \label{tab:av2-state-wise}
    \begingroup
    \small
    \setlength{\tabcolsep}{3pt}
    \renewcommand{\arraystretch}{1.1}
    \begin{tabular}{@{}l
        *{8}{S[table-format=2.2,detect-weight=true,mode=text]}@{}}
        \toprule
        \textbf{Method}
        & {\textbf{Neither}}
        & {\textbf{Camera}}
        & {\textbf{Object}}
        & {\textbf{Both}}
        & {\textbf{Overall}}
        & {\textbf{Macro}}
        & {\textbf{Std} $\downarrow$}
        & {\textbf{Min}} \\
        \midrule
        Raw VLM
        & 64.29 & 32.97 & 55.00 & 31.35
        & 38.75 & 45.90 & 14.14 & 31.35 \\

        Fine-tuning
        & 52.86 & 75.14 & 55.00 & 54.05
        & 62.08 & 59.26 & 9.20 & 52.86 \\

        4DP-QA~\citep{cho2026fourdpqa}
        & \bfseries 68.57
        & 60.54
        & \bfseries 92.50
        & 83.24
        & 73.13
        & \bfseries 76.21
        & 12.44
        & 60.54 \\

        4D-RGPT~\citep{yang2026rgpt}
        & 47.14
        & \bfseries 75.68
        & 55.00
        & 51.89
        & 60.62
        & 57.43
        & 10.90
        & 47.14 \\

        \textbf{MoSDeR (Ours)}
        & \bfseries 68.57
        & 74.05
        & 62.50
        & \bfseries 86.49
        & \bfseries 77.08
        & 72.90
        & \bfseries 8.84
        & \bfseries 62.50 \\
        \bottomrule
    \end{tabular}
    \endgroup
\end{table}

As shown in \cref{tab:av2-state-wise}, MoSDeR achieves the highest pooled accuracy (77.08\%), outperforming 4DP-QA by 3.95 percentage points, and obtains the highest accuracy on concurrent motion (86.49\% versus 83.24\% on \textit{Both}). It also yields the lowest dispersion across state-wise accuracies (standard deviation of 8.84 points) and the highest worst-state accuracy (62.50\%), indicating a clearly more balanced performance profile across the four motion states of AV2.

The advantage is not uniform across all states. 4DP-QA attains a higher macro-average accuracy (76.21\% versus 72.90\%), and this edge is driven mainly by its substantially higher \textit{Object-only} accuracy (92.50\% versus 62.50\%). Thus, MoSDeR's advantage on AV2 arises from stronger pooled and concurrent-motion performance, a higher worst-state performance floor, and more balanced cross-state behavior, rather than from dominance on every individual motion state.
Because all samples in this analysis come from the same source dataset, cross-dataset source identity cannot account for these state-wise differences. The results therefore provide complementary evidence that MoSDeR's gains are not solely attributable to priors tied to the source dataset.

\FloatBarrier

\subsection{Downstream Qualitative Analysis}
\label{subsec:downstream-qualitative-analysis}

\begin{figure}[!htbp]
    \centering
    \includegraphics[width=0.75\linewidth]{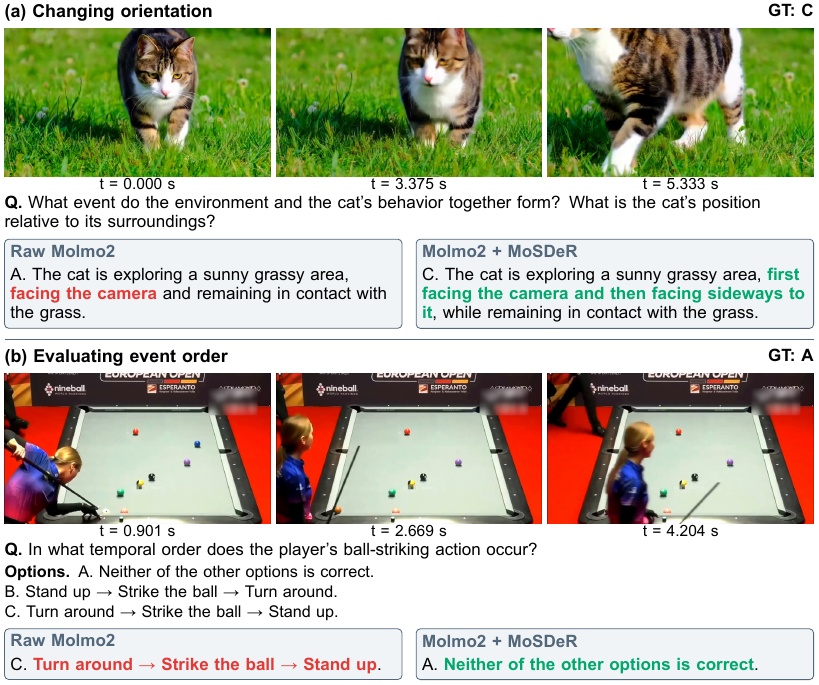}
    \caption{\textbf{Qualitative results on OmniVCHall.} MoSDeR corrects answers without target boxes.}
    \label{fig:qualitative-omni}
\end{figure}
The OmniVCHall examples in \cref{fig:qualitative-omni} illustrate corrected
temporal answer selection after downstream adaptation without supplied target
boxes. For the cat, MoSDeR preserves the shared scene description while
capturing the change from facing the camera to facing sideways. For the pool
player, it rejects both proposed event orders without asserting a replacement
chronology. The displayed texts expand recorded option selections rather than
represent free-form explanations. Together, these cases show complementary
temporal corrections, recognizing an orientation change and rejecting
unsupported event orderings in questions without any explicit motion-source labels.

\subsection{Computational Efficiency}
\label{subsec:computational-efficiency}

\cref{tab:computational-efficiency} reports the complete parameter and runtime
measurements corresponding to the main-text efficiency analysis. Across the
three backbones, MoSDeR uses 2.573--3.015M trainable parameters, 4.2--12.5\%
fewer than budget-matched fine-tuning, while its latency differs by only
$-$0.9\% to $+$6.6\%. Counts exclude the frozen allocator (0.46--0.52M), which
is fitted once and never updated during adaptation, so the comparison therefore
reflects adapted capacity. 4DP-QA provides lower latency but requires 35.6--44.2$\times$
more trainable parameters than MoSDeR, and 4D-RGPT requires 8.7--9.0$\times$ more
and is consistently slower. Peak memory is the main trade-off, as MoSDeR uses
27.54--33.05\,GB, exceeding budget-matched fine-tuning across all three
backbones despite comparable latency and throughput across all measured backbone--method configurations.

\begin{table}[!h]
    \centering
    \caption{\textbf{Parameter and runtime efficiency on MoSA.}
        The table reports trainable parameters, peak memory, inference latency,
        and throughput for all three backbones.}
    \label{tab:computational-efficiency}
    \begingroup
    \small
    \setlength{\tabcolsep}{7pt}
    \renewcommand{\arraystretch}{1.1}
    \begin{tabular}{@{}l
        S[table-format=3.3,detect-weight=true,mode=text]
        S[table-format=2.2,detect-weight=true,mode=text]
        S[table-format=1.3,detect-weight=true,mode=text]
        S[table-format=1.3,detect-weight=true,mode=text]@{}}
        \toprule
        \multirow{2.5}{*}{\textbf{Model / Method}}
         & \multicolumn{1}{c}{\textbf{Adaptation}}
         & \multicolumn{3}{c}{\textbf{Runtime}}                            \\
        \cmidrule(lr){2-2}\cmidrule(lr){3-5}
         & {Trainable (M)}
         & {Peak Mem. (GB)}
         & {Latency (s)}
         & {Samples/s}                                                     \\
        \midrule
        NVILA + Fine-tuning
         & 2.884                                   & 25.09 & 1.481 & 0.675 \\
        NVILA + 4DP-QA~\citep{cho2026fourdpqa}
         & 113.789                                 & 33.96 & 0.887 & 1.127 \\
        NVILA + 4D-RGPT~\citep{yang2026rgpt}
         & 23.074                                  & 34.69 & 2.465 & 0.406 \\
        NVILA + MoSDeR (Ours)
         & 2.573                                   & 33.05 & 1.579 & 0.633 \\
        \addlinespace[2pt]

        Qwen3 + Fine-tuning
         & 3.408                                   & 22.08 & 3.298 & 0.303 \\
        Qwen3 + 4DP-QA~\citep{cho2026fourdpqa}
         & 127.159                                 & 28.87 & 0.774 & 1.292 \\
        Qwen3 + 4D-RGPT~\citep{yang2026rgpt}
         & 26.482                                  & 35.25 & 5.131 & 0.195 \\
        Qwen3 + MoSDeR (Ours)
         & 2.982                                   & 30.43 & 3.267 & 0.306 \\
        \addlinespace[2pt]

        Molmo2 + Fine-tuning
         & 3.146                                   & 19.21 & 1.203 & 0.831 \\
        Molmo2 + 4DP-QA~\citep{cho2026fourdpqa}
         & 107.236                                 & 22.77 & 0.817 & 1.224 \\
        Molmo2 + 4D-RGPT~\citep{yang2026rgpt}
         & 26.220                                  & 33.11 & 2.161 & 0.463 \\
        Molmo2 + MoSDeR (Ours)
         & 3.015                                   & 27.54 & 1.266 & 0.790 \\
        \bottomrule
    \end{tabular}
    \endgroup
\end{table}

\FloatBarrier

\subsection{Hyperparameter Sensitivity}
\label{subsec:hyperparameter-sensitivity}

\begin{table}[!htbp]
    \centering
    \caption{\textbf{Hyperparameter sensitivity on MoSA validation set.}
        Gray rows mark defaults.}
    \label{tab:hyperparameter-sweep-index}
    \begingroup
    \small
    \setlength{\tabcolsep}{6pt}
    \begin{tabular}{@{}c*{5}{S[table-format=2.2,detect-weight=true,mode=text]}@{}}
        \toprule
        \textbf{Value}                     & {\textbf{Neither}}                 & {\textbf{Camera}} & {\textbf{Object}} & {\textbf{Both}} & {\textbf{Overall}} \\
        \midrule
        \multicolumn{6}{@{}l}{\textbf{Bottleneck width} $d_b$}                                                                                         \\
        16                                 & 94.33                             & 95.00           & 93.33           & 73.00           & 88.92           \\
        \rowcolor{black!8} \bfseries 32    & \bfseries 87.00                   & \bfseries 83.67 & \bfseries 96.00 & \bfseries 90.00 & \bfseries 89.17 \\
        64                                 & 85.33                             & 82.67           & 93.67           & 86.67           & 87.08           \\
        \addlinespace[2pt]
        \multicolumn{6}{@{}l}{\textbf{Decoder rank} $r$}                                                                                               \\
        4                                  & 86.33                             & 83.33           & 93.67           & 92.00           & 88.83           \\
        \rowcolor{black!8} \bfseries 8     & \bfseries 87.00                   & \bfseries 83.67 & \bfseries 96.00 & \bfseries 90.00 & \bfseries 89.17 \\
        16                                 & 85.67                             & 83.33           & 94.67           & 87.33           & 87.75           \\
        \addlinespace[2pt]
        \multicolumn{6}{@{}l}{\textbf{Injection scale} $\eta$}                                                                                         \\
        0.010                              & 83.33                             & 87.33           & 96.00           & 90.00           & 89.17           \\
        0.025                              & 84.67                             & 86.00           & 96.00           & 90.00           & 89.17           \\
        \rowcolor{black!8} \bfseries 0.050 & \bfseries 87.00                   & \bfseries 83.67 & \bfseries 96.00 & \bfseries 90.00 & \bfseries 89.17 \\
        0.075                              & 86.33                             & 82.33           & 96.00           & 90.33           & 88.75           \\
        0.100                              & 85.67                             & 80.00           & 95.67           & 89.33           & 87.67           \\
        \addlinespace[2pt]
        \multicolumn{6}{@{}l}{\textbf{Sampled frames}}                                                                                         \\
        8                             & 84.33                             & 85.67           & 95.33           & 87.00           & 88.08           \\
        12                              & 85.33                             & 85.67           & 95.67           & 87.67           & 88.58           \\
        \rowcolor{black!8} \bfseries 20 & \bfseries 87.00                   & \bfseries 83.67 & \bfseries 96.00 & \bfseries 90.00 & \bfseries 89.17 \\
        32                              & 88.33                             & 75.67           & 96.00           & 83.33           & 85.83           \\
        \addlinespace[2pt]
        \multicolumn{6}{@{}l}{\textbf{Residual bound} $\beta$}                                                                                         \\
        0.025                              & 86.33                             & 85.33           & 93.67           & 88.67           & 88.50           \\
        0.050                              & 86.67                             & 85.00           & 94.67           & 89.00           & 88.83           \\
        \rowcolor{black!8} \bfseries 0.100 & \bfseries 87.00                   & \bfseries 83.67 & \bfseries 96.00 & \bfseries 90.00 & \bfseries 89.17 \\
        0.150                              & 85.33                             & 81.33           & 96.33           & 91.33           & 88.58           \\
        0.200                              & 81.33                             & 79.67           & 95.33           & 91.00           & 86.83           \\
        \bottomrule
    \end{tabular}
    \endgroup
\end{table}

\cref{tab:hyperparameter-sweep-index} shows a broad stable region rather than
a single favorable setting. Overall accuracy is 88.92/89.17/87.08\% for
$d_b={}$16/32/64 and 88.83/89.17/87.75\% for $r={}$4/8/16, indicating that
moderate capacity is sufficient and larger settings provide no consistent
benefit. The injection scale is especially stable, as every value from 0.010 to
0.050 yields 89.17\% Overall despite redistributing accuracy across states,
while 0.075 remains at 88.75\%. Object and Both accuracy are nearly invariant to $\eta$,
consistent with the ablation finding that decoder routing is the primary pathway
and visual injection provides a complementary refinement (see \cref{tab:ablation}).
The residual bound likewise forms a plateau
from 0.025 to 0.150 (88.50--89.17\%), with a clearer decline only at 0.200
(86.83\%). State-wise changes are more pronounced than the aggregate trend.
For example, $d_b={}$16 favors Neither and Camera but weakens Both, whereas $r={}$4 improves
Both while reducing Object. Performance remains stable without narrow tuning,
as the 12--32-frame settings stay within 3.34\% of the selected result, confirming a stable range of temporal sampling densities.

\subsection{Qualitative Case Audit on MoSA}
\label{subsec:qualitative-case-audit}

\cref{tab:qualitative-audit} audits fixed counts. Relative to Raw Molmo2,
MoSDeR raises Camera-only/Object-only/Both-source correct cases from 10/65/3 to
73/92/89. The Both-source gain supports non-exclusive composition over
single-source selection. Target-switch pairs improve from 12 to 52 but remain
lowest, indicating stronger yet target-sensitive binding. This balanced audit
complements full-distribution evaluation and localizes remaining attribution
errors.

\begin{table}[!ht]
    \centering
    \caption{\textbf{Audit of representative qualitative cases.}
        Counts come from a fixed Molmo2 validation audit under the common evaluation protocol in \cref{tab:bench-mixed-qa}.}
    \label{tab:qualitative-audit}
    \begingroup
    \small
    \setlength{\tabcolsep}{3pt}
    \renewcommand{\arraystretch}{1.05}
    \begin{tabular}{@{}lcccl@{}}
        \toprule
        \textbf{Case type}
         & \textbf{Cases}
         & \textbf{Raw correct}
         & \textbf{MoSDeR correct}
         & \textbf{Primary question}                             \\
        \midrule
        Camera-only motion
         & 100
         & 10/100
         & 73/100
         & Is viewpoint change camera-induced?                    \\

        Object-only motion
         & 100
         & 65/100
         & 92/100
         & Is target motion separated from static view?           \\

        Both-source motion
         & 100
         & 3/100
         & 89/100
         & Are both sources identified?                            \\

        Target-switch pairs
         & 100
         & 12/100
         & 52/100
         & Does judgment change with target?                       \\
        \bottomrule
    \end{tabular}
    \endgroup
\end{table}

\FloatBarrier
\begingroup
\section{Additional Controls and Analyses}
\label{sec:review-results}

This section reports additional controls and analyses of MoSDeR.
Unless stated otherwise, all experiments use Molmo2, the MoSA training data of \cref{tab:mosa-main-results}, and the MoSA test set.

\subsection{Full Fine-Tuning and RLVR}
\label{subsec:review-fullft}

Full fine-tuning unfreezes the vision encoder and the language model.
RLVR~\citep{lambert2025tulu3} uses GRPO~\citep{shao2024deepseekmath} with the evaluation rule as reward. A response earns 1 when its four-field output parses and its answer to the assigned question is exactly correct, and 0 otherwise.
We run GRPO at two budgets. The matched version starts from LoRA fine-tuning and updates the same 3.15M parameters, and the full version starts from full fine-tuning and updates all 7.76B parameters, including the vision encoder.
GRPO samples 8 responses per prompt, with KL coefficient $\beta={}$0.04 and clipping range $\epsilon={}$0.2, and the checkpoint is selected by early stopping on the validation set.
GRPO raises Overall accuracy at both budgets, mostly on the single-source states, while concurrent motion reaches at most 62.00\% against 88.67\% for MoSDeR.
To diagnose the errors, \cref{tab:review-controls-a}(b) maps the answer to each of the 300 concurrent-motion test samples to the motion state it implies. Almost every wrong answer implies a single source, mostly camera-only motion. When both sources move, these models thus attribute the whole motion to the camera, consistent with camera motion changing the entire frame and absorbing the motion of the target. MoSDeR, whose object route compares the target with its context, recovers 266 of the 300 cases, and its 34 remaining errors are mostly of the same kind (30 camera-only), in line with \cref{fig:unified-analysis-e}, where camera-only motion is the strongest incorrect alternative on concurrent motion. Concurrent motion is therefore the hardest state for every trained model in \cref{tab:review-controls-a}, and the source routes resolve most of it.
\cref{fig:review-controls-a} summarizes the results, and \cref{subsec:review-data} further shows that, within the MoSA training set, more data does not close the gap for supervised fine-tuning either.

\begin{table}[!htbp]
    \centering
    \caption{\textbf{Stronger training on the MoSA test set (Molmo2).}}
    \label{tab:review-controls-a}
    \small
    \setlength{\tabcolsep}{4pt}
    \begin{subtable}{\linewidth}
    \centering
    \caption{Accuracy (\%).}
    \label{tab:review-controls-a-acc}
    \begin{tabular}{@{}lrrrrrr@{}}
    \toprule
    \textbf{Method} & \textbf{Trainable} & \textbf{Neither} & \textbf{Camera} & \textbf{Object} & \textbf{Both} & \textbf{Overall} \\
    \midrule
    LoRA fine-tuning & 3.15M & 87.00 & 75.00 & 73.33 & 52.00 & 71.83 \\
    GRPO, matched & 3.15M & 89.67 & 89.00 & 77.33 & 58.33 & 78.58 \\
    Full fine-tuning & 7.76B & 92.00 & 90.67 & 82.67 & 52.00 & 79.33 \\
    GRPO, full & 7.76B & 92.33 & 94.33 & 82.67 & 62.00 & 82.83 \\
    MoSDeR & 3.02M & 89.33 & 82.33 & 92.00 & 88.67 & 88.08 \\
    \bottomrule
    \end{tabular}
    \end{subtable}

    \vspace{8pt}
    \begin{subtable}{\linewidth}
    \centering
    \caption{Motion state implied by the answer on the 300 concurrent-motion (Both) samples.}
    \label{tab:review-controls-a-err}
    \begin{tabular}{@{}lrrrrr@{}}
    \toprule
    \textbf{Implied state} & \textbf{LoRA FT} & \textbf{GRPO, matched} & \textbf{Full FT} & \textbf{GRPO, full} & \textbf{MoSDeR} \\
    \midrule
    Both (correct) & 156 & 175 & 156 & 186 & 266 \\
    Camera-only & 134 & 108 & 144 & 110 & 30 \\
    Object-only & 3 & 17 & 0 & 4 & 3 \\
    Neither & 7 & 0 & 0 & 0 & 1 \\
    \bottomrule
    \end{tabular}
    \end{subtable}
\end{table}

\subsection{Route Disabling at Inference}
\label{subsec:review-route}

To test whether each route carries its intended source, we zero the visual injection and decoder branch of one route at inference without retraining.
\cref{tab:review-controls-b} reports state-wise accuracy with the change from the full model as a superscript, summarized in \cref{fig:review-controls-c}.
On the single-source states, disabling a route mainly removes its own source, with drops of 16.00\% and 32.00\% against changes of 2.33\% and 2.00\% on the other source.
Neither and Both require judging both sources and drop under either removal, which shows that the two routes act jointly on these states.

\begin{table}[!htbp]
    \centering
    \caption{\textbf{Disabling one route at inference on the MoSA test set (Molmo2).} Accuracy (\%), with the change from the full model as a superscript. Neither route is retrained.}
    \label{tab:review-controls-b}
    \small
    \setlength{\tabcolsep}{4pt}
    \begin{tabular}{@{}lrrrrr@{}}
    \toprule
    \textbf{Route} & \textbf{Neither}\dlt{} & \textbf{Camera}\dlt{} & \textbf{Object}\dlt{} & \textbf{Both}\dlt{} & \textbf{Overall}\dlt{} \\
    \midrule
    Full MoSDeR & 89.33\dlt{} & 82.33\dlt{} & 92.00\dlt{} & 88.67\dlt{} & 88.08\dlt{} \\
    Camera off & 22.33\dlt{--67.00} & 66.33\dlt{--16.00} & 89.67\dlt{--2.33} & 50.33\dlt{--38.33} & 57.17\dlt{--30.92} \\
    Object off & 65.00\dlt{--24.33} & 80.33\dlt{--2.00} & 60.00\dlt{--32.00} & 46.33\dlt{--42.33} & 62.92\dlt{--25.17} \\
    \bottomrule
\end{tabular}
\end{table}

\subsection{Training-Data Scale}
\label{subsec:review-data}

We train fine-tuning and MoSDeR with 25\%, 50\%, 75\%, and 100\% of the state-balanced training set.
As shown in \cref{tab:review-data}, fine-tuning gains only 1.67\% from 25\% to 100\% of the data, whereas MoSDeR gains 17.00\% and its lead grows from 0.92\% to 16.25\%.
The gap therefore widens rather than closes as more of the available training data is used.\
These runs use one backbone and at most the full MoSA training set. They show how the gap behaves within this range, not whether much larger training sets or other training recipes would close it on concurrent motion.

\begin{table}[!htbp]
    \centering
    \caption{\textbf{Overall accuracy (\%) versus training data (Molmo2).}}
    \label{tab:review-data}
    \small
    \begin{tabular}{@{}lrrrr@{}}
        \toprule
        \textbf{Training data} & \textbf{25\%} & \textbf{50\%} & \textbf{75\%} & \textbf{100\%} \\
        \midrule
        Fine-tuning & 70.17 & 70.50 & 71.00 & 71.83 \\
        MoSDeR & 71.08 & 80.75 & 85.75 & 88.08 \\
        Gap (\%) & 0.92 & 10.25 & 14.75 & 16.25 \\
        \bottomrule
    \end{tabular}
\end{table}

\subsection{Group-Bootstrap Intervals}
\label{subsec:review-ci}

MoSA samples are target-level and not independent videos (see \cref{tab:bench-splits}), so we resample the 34 test acquisition groups with 1,000 bootstrap draws.
The 95\% intervals of the MoSDeR minus fine-tuning gap in Overall accuracy exclude zero on all backbones (see \cref{tab:review-ci}).

\begin{table}[!htbp]
    \centering
    \caption{\textbf{MoSDeR minus fine-tuning in Overall accuracy on the MoSA test set, with group-bootstrap 95\% intervals.} The 34 test acquisition groups are resampled 1,000 times.}
    \label{tab:review-ci}
    \small
    \begin{tabular}{@{}lrr@{}}
        \toprule
        \textbf{Backbone} & \textbf{Gap (\%)} & \textbf{95\% interval} \\
        \midrule
        NVILA & 11.08 & 5.58--17.00 \\
        Qwen3 & 11.75 & 7.85--16.35 \\
        Molmo2 & 16.25 & 11.80--21.81 \\
        \bottomrule
    \end{tabular}
\end{table}

\subsection{Longer Clips}
\label{subsec:review-long}

MoSA samples windows of 1.0--2.5\,s from its source sequences. To test longer clips, we resample 122 windows of 5\,s from the same AV2 test sequences with the labeling rules of \cref{tab:bench-motion-criteria}, keeping the 20 input frames, so each window is sampled about half as densely.
On Molmo2, MoSDeR reaches 81.15\% (99/122) and fine-tuning 66.39\% (81/122) on them (see \cref{tab:review-long}). The 14.75\% lead matches the 15.00\% lead on the standard windows, so the gain does not depend on short clips.
This agrees with the frame-count sweep, where 12 to 32 input frames stay within 3.34\% of the selected result (see \cref{subsec:hyperparameter-sensitivity}). The gain is therefore not tied to the standard clip length or sampling density within this range.
For much longer videos, a fixed frame budget can no longer cover every motion segment, and accuracy then depends mainly on how key frames or segments are selected. Such a selection front end is complementary to MoSDeR, which then attributes the observed motion to its physical source within each selected segment of the video.

\begin{table}[!htbp]
    \centering
    \caption{\textbf{AV2 windows of different lengths (Molmo2).} Accuracy (\%) on the test samples.}
    \label{tab:review-long}
    \small
    \begin{tabular}{@{}lrrrrr@{}}
        \toprule
        \textbf{Windows} & \textbf{Length} & \textbf{Frames} & \textbf{Samples} & \textbf{Fine-tuning} & \textbf{MoSDeR} \\
        \midrule
        Standard & 2.5\,s & 20 & 480 & 62.08 & 77.08 \\
        Longer & 5\,s & 20 & 122 & 66.39 & 81.15 \\
        \bottomrule
    \end{tabular}
\end{table}

\subsection{Predicted Target Masks on MoSA}
\label{subsec:review-mask}

To evaluate $P(y_c,y_o\mid V,q)$ without target boxes, we replace box-derived masks by predicted masks on MoSA. As in the downstream setting, one allocator (see \cref{subsec:implementation-modules}) is fitted only on target boxes of the MoSA training set and then frozen, and its masks replace the boxes for fine-tuning, 4DP-QA, and MoSDeR alike, so no test box enters any model.
Over all 1,200 test samples, the peak of the predicted $M_q$ lies inside the target box in 60.37\% of frames, against 35.42\% for the frame center and 8.35\% for a random point, and its IoU of 0.46 after thresholding doubles the 0.22 of a fixed center box.
With predicted masks, MoSDeR reaches 76.67\% Overall accuracy, compared with 88.08\% with boxes, while 4DP-QA and fine-tuning given the same masks reach 73.08\% and 65.50\%, compared with 83.83\% and 71.83\% with boxes (see \cref{fig:review-controls-d} and \cref{tab:review-mask}). \cref{tab:review-boxfree} adds the state-wise results. MoSDeR thus stays the most accurate without boxes and leads by 19.00\% and 30.00\% on Both. Even with predicted masks, it exceeds fine-tuning with ground-truth boxes by 4.83\% Overall and by 27.33\% on Both. The loss concentrates on object-only motion. Neither also drops, consistent with a misplaced mask passing motion from other regions to the object route when the target is static. Camera-only accuracy does not drop, since the camera route reads the context stream $1-M_q$, which still covers the scene when the mask is misplaced.

\begin{table}[!htbp]
    \centering
    \caption{\textbf{Boxes versus predicted masks on MoSA (Molmo2).} Mask quality and accuracy (\%).}
    \label{tab:review-mask}
    \small
    \begin{tabular}{@{}llrrrr@{}}
        \toprule
        \textbf{Method} & \textbf{Target input} & \textbf{Peak in box} & \textbf{IoU} & \textbf{Both} & \textbf{Overall} \\
        \midrule
        Fine-tuning & ground-truth box & n/a & n/a & 52.00 & 71.83 \\
        4DP-QA & ground-truth box & n/a & n/a & 78.67 & 83.83 \\
        MoSDeR & ground-truth box & n/a & n/a & 88.67 & 88.08 \\
        \midrule
        Fine-tuning & predicted mask & 60.37 & 0.46 & 49.33 & 65.50 \\
        4DP-QA & predicted mask & 60.37 & 0.46 & 60.33 & 73.08 \\
        MoSDeR & predicted mask & 60.37 & 0.46 & 79.33 & 76.67 \\
        \bottomrule
    \end{tabular}
\end{table}

\begin{table}[!htbp]
    \centering
    \caption{\textbf{Ground-truth boxes versus predicted masks on the MoSA test set (Molmo2).} Accuracy (\%), with the change from the box input as a superscript. FT denotes fine-tuning.}
    \label{tab:review-boxfree}
    \small
    \setlength{\tabcolsep}{4pt}
    \begin{tabular}{@{}lrrrrr@{}}
    \toprule
    \textbf{Input} & \textbf{Neither}\dlt{} & \textbf{Camera}\dlt{} & \textbf{Object}\dlt{} & \textbf{Both}\dlt{} & \textbf{Overall}\dlt{} \\
    \midrule
    FT (box) & 87.00\dlt{} & 75.00\dlt{} & 73.33\dlt{} & 52.00\dlt{} & 71.83\dlt{} \\
    FT (mask) & 89.00\dlt{+2.00} & 58.33\dlt{--16.67} & 65.33\dlt{--8.00} & 49.33\dlt{--2.67} & 65.50\dlt{--6.33} \\
    \midrule
    4DP-QA (box) & 92.67\dlt{} & 65.00\dlt{} & 99.00\dlt{} & 78.67\dlt{} & 83.83\dlt{} \\
    4DP-QA (mask) & 94.67\dlt{+2.00} & 69.33\dlt{+4.33} & 68.00\dlt{--31.00} & 60.33\dlt{--18.33} & 73.08\dlt{--10.75} \\
    \midrule
    MoSDeR (box) & 89.33\dlt{} & 82.33\dlt{} & 92.00\dlt{} & 88.67\dlt{} & 88.08\dlt{} \\
    MoSDeR (mask) & 77.67\dlt{--11.67} & 82.33\dlt{+0.00} & 67.33\dlt{--24.67} & 79.33\dlt{--9.33} & 76.67\dlt{--11.42} \\
    \bottomrule
\end{tabular}
\end{table}

\endgroup

\stopcontents[appendices]

\end{document}